\documentclass[10pt,twocolumn,letterpaper]{article}

\PassOptionsToPackage{table}{xcolor}
\usepackage[pagenumbers]{cvpr}

\usepackage{cuted}

\usepackage{currfile}

\usepackage{caption}
\newcommand{\wayne}[1]{{\color{blue}[Wayne: #1]}}
\newcommand{\bang}[1]{{\color{red}[Bang: #1]}}
\renewcommand{\wayne}[1]{\ignorespaces}
\renewcommand{\bang}[1]{\ignorespaces}

\usepackage[T1]{fontenc}

\usepackage{booktabs}
\usepackage{array}
\usepackage{twemojis}
\usepackage{multirow}
\usepackage{placeins}
\usepackage{algorithm}
\usepackage[noend]{algpseudocode}

\usepackage{amsmath,amssymb}
\usepackage{xcolor}
\usepackage{tikz}
\usetikzlibrary{arrows.meta,positioning,fit,calc}
\definecolor{ourscolor}{RGB}{232,243,236}
\definecolor{vlmcolor}{RGB}{47,111,179}
\definecolor{llmcolor}{RGB}{184,116,26}
\definecolor{anccolor}{RGB}{31,138,91}
\definecolor{viscolor}{RGB}{96,72,168}
\newcommand{\ours}{Duet-OPD}
\definecolor{pilotvis}{HTML}{E8772E}
\definecolor{nlgray}{HTML}{9AA3AE}
\definecolor{markblue}{HTML}{2F5D9E}
\definecolor{chipc}{HTML}{6F9BD1}
\definecolor{vlmc}{HTML}{2F5D8C}
\definecolor{badc}{HTML}{C8553D}

\newcommand{\tabnum}[1]{\textcolor{markblue}{\bfseries #1}}
\newcommand{\hlv}[1]{{\setlength{\fboxsep}{0.5pt}\colorbox{pilotvis!28}{\strut #1}}}
\newcommand{\oursicon}{\twemoji{musical notes}\,}

\definecolor{cvprblue}{rgb}{0.21,0.49,0.74}
\usepackage[breaklinks,colorlinks,allcolors=cvprblue]{hyperref}

\hypersetup{
    pdftitle={Duet-OPD: Seeing with VLM, Reasoning with LLM},
    pdfauthor={Wenxuan Zhu, Shuming Liu, Jinjie Mai, Bang An, Wenqing Cui, Osama N Hassan, Bing Li, Fida Mohammad Thoker, Peter Wonka, Yibo Yang, Bernard Ghanem}
}

\title{\twemoji[height=0.95em]{musical notes}\,Duet-OPD: Seeing with VLM, Reasoning with LLM}

\makeatletter
\patchcmd{\@maketitle}{\vspace*{24pt}}{\vspace*{14pt}}{}{}
\patchcmd{\@maketitle}{\vspace*{12pt}}{\vspace*{3pt}}{}{}
\makeatother

\author{
    Wenxuan Zhu\textsuperscript{1}\quad Shuming Liu\textsuperscript{1}\quad Jinjie Mai\textsuperscript{1}\quad Bang An\textsuperscript{1}\quad Wenqing Cui\textsuperscript{1}\quad Osama N Hassan\textsuperscript{1}\\[3pt]
    Bing Li\textsuperscript{1}\quad Fida Mohammad Thoker\textsuperscript{1}\quad Peter Wonka\textsuperscript{1}\quad Yibo Yang\textsuperscript{2}\quad Bernard Ghanem\textsuperscript{1}\\[5pt]
    \normalsize \textsuperscript{1}\,King Abdullah University of Science and Technology\qquad \textsuperscript{2}\,Shanghai Jiao Tong University
}

\begin{document}
\maketitle
\begin{abstract}
We present \ours{}, an on-policy distillation (OPD) method that trains a \wayne{Shall we remove small here? sounds like weakening our contrib} vision-language model (VLM) with two kinds of teachers: a VLM teacher, which sees the image, and a text-only large language model (LLM) teacher, which cannot see the image but may have stronger reasoning ability.
Like a duet in which each singer takes one part, \ours{} splits the student's response into visual and reasoning tokens by how much each token's prediction changes when the image is degraded, and gives each part its own teacher.
With both teachers (dual-teacher setting), visual tokens are supervised by the VLM teacher and reasoning tokens by the LLM teacher.
With only the LLM teacher (single-teacher setting), visual tokens are anchored to the frozen initial student, and reasoning tokens are supervised by the LLM teacher.
We evaluate on three student--teacher pairs (Qwen2.5-VL, Qwen3-VL, InternVL3.5) and multiple benchmarks.
In both settings, \ours{} outperforms the baselines in terms of visual reasoning and visual perception benchmarks.\footnote{\url{https://github.com/WenxuanZhu1103/Duet-OPD}}
\end{abstract}

\section{Introduction}
\label{sec:intro}

On-policy distillation (OPD)~\cite{gu2024minillm,agarwal2024gkd} trains a student on its own samples: the student generates a response, a teacher scores every token of it, and the student minimizes a per-token divergence to the teacher.
Compared with reinforcement learning from sparse rewards such as GRPO~\cite{shao2024deepseekmath}, OPD gives dense token-level supervision, and it reaches the same accuracy with far less compute~\cite{lu2025onpolicy}.
At the same time, there are text-only large language models (LLMs) with strong reasoning ability; for example, on Arena-Hard v2, Qwen3-4B-Instruct-2507 scores 43.4, while the vision-language model (VLM) Qwen3-VL-4B-Instruct scores 30.4~\cite{yang2025qwen3,bai2025qwen3vl}.
Using such an LLM as the teacher of a small VLM is therefore attractive.

\begin{figure}[t]
\centering
\includegraphics[width=\linewidth]{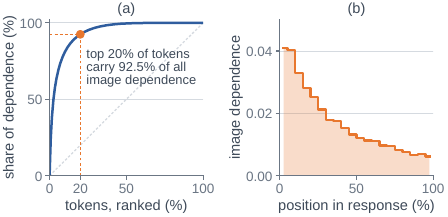}
\caption{Few tokens depend on the image. Image dependence: change of the student's next-token distribution when the image is degraded. (a) The 20\% most image-dependent tokens carry 92.5\% of the total. (b) These tokens concentrate near the beginning of the response.}
\label{fig:pilot}
\end{figure}

The difficulty is that an LLM teacher cannot see the image, yet it must score a response whose prefix contains facts read from the image.
Existing methods avoid this blind supervision in two ways, and both have a cost.
VOLD~\cite{bousselham2026vold} trains only on text-only problems, so the LLM teacher never scores a response to an image.
This removes the blind prefix, but it also gives up image--text training data: the student learns to reason, yet receives no signal on reading images, and its reasoning gains can come with weaker perception.
H-OPD~\cite{yin2026hopd} keeps image--text data, but depends on an additional VLM to write an offline text description of each image, which is then given to the LLM teacher.
A short description cannot preserve every detail of a geometry diagram or a dense chart, such as spatial relations or a small label; when a question depends on a detail the description leaves out, the LLM teacher supervises the student with wrong visual facts.

We take a different view by asking which tokens actually need the image.
For each token of the student's own response, we compare its next-token distributions with the original image and with a degraded image (\cref{fig:pilot}).
The Jensen--Shannon divergence (JSD) between the two is highly sparse: on 400 responses of Qwen3-VL-2B, the top 20\% of tokens carry 92.5\% of the total JSD.
These visual tokens are the values, labels, and relations read from the image; the rest are reasoning and language that do not change when the image is degraded.
The two kinds of tokens also differ for the LLM teacher: in the example of \cref{tab:top3}, the LLM teacher, which cannot see the image, puts most of its probability on other tokens at the visual tokens.
Over the same 400 responses, the KL divergence between the two teachers is 1.50 on the visual tokens and 0.29 on the rest.

\begin{figure*}[t]
\centering
\includegraphics[width=\textwidth]{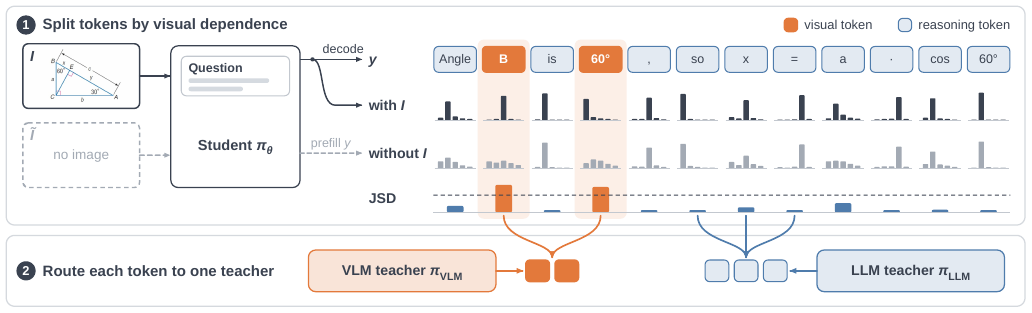}
\caption{Overview of \ours{}. The student scores each token of its own response by the JSD between its next-token distributions with and without the image; the 20\% of tokens with the highest score are visual tokens (orange), and the rest are reasoning tokens (blue). Visual tokens learn from the VLM teacher and reasoning tokens from the LLM teacher, which reads only the question. Without a VLM teacher, the frozen initial student $\pi_0$ supervises the visual tokens.\wayne{The figure looks like generated by GPT? Better to beautify and fine-tune it a bit because it seems a bit common AI slop style.} }
\label{fig:method}
\end{figure*}

Based on this observation, we propose \ours{}, which assigns each token of the student's response to one teacher (\cref{fig:method}).
\ours{} divides the student's response into visual and reasoning tokens based on their dependence on the image.
Visual tokens learn from a VLM that sees the image, while reasoning tokens learn from the text-only LLM teacher.
With a VLM teacher available (dual-teacher setting), the VLM teacher supervises the visual tokens.
Without a VLM teacher, we anchor visual tokens to the frozen initial student's image-conditioned predictions.

We evaluate \ours{} on three VLM families across ten benchmarks covering visual reasoning and perception.
In both dual- and single-teacher settings, \ours{} achieves the best overall performance compared with other baselines, improving reasoning while largely preserving visual perception.
Ablation studies show that selecting visual tokens by image dependence is more effective than random or position-based selection, and that anchoring them to the frozen initial student is essential when no VLM teacher is available.
Further analysis shows that the text-only LLM teacher disagrees most with the VLM teacher on the small fraction of tokens that depend on the image.

 We summarize our contributions as follows:
\begin{itemize}
\item We show that the image dependence of a VLM response is concentrated on a small fraction of its tokens, and that a text-only LLM teacher gives unreliable supervision exactly on these visual tokens.
\item We propose \ours{}, which enables a text-only LLM teacher to teach a VLM student on multimodal data. It splits the student's response into visual and reasoning tokens by image dependence and gives each part its own teacher, and works with both a VLM and an LLM teacher, or with an LLM teacher alone by anchoring the visual tokens to the frozen initial student.
\item We conduct experiments on three VLM families and ten benchmarks, where \ours{} outperforms the strongest baselines in both visual reasoning and visual perception in both settings, and ablations show that both the image-dependence split and the anchor are necessary.
\end{itemize}

\wayne{I feel like verifying our motivation is very important. The paper heavily rests on three hypothesis, and each needs strong evidence. Right now the intro only has the JSD sparsity number and a placeholder figure; I hope it can be filled with strong evidence.
\begin{enumerate}
\item \textbf{The VLM can already read the image ACCURATELY; it lacks reasoning.} Maybe show the base students' perception scores plus the JSD sparsity statistic.
\item \textbf{The top-20\% JSD split really finds the visual tokens.} VA-OPD and VPPO use the same idea, so we cite them as proof. But could be better we also verify this claim: a highlighted example with the two teachers' top-3 predictions, and the missing statistic (on $\mathcal{V}$ the LLM teacher disagrees with the VLM teacher; on $\mathcal{R}$ they agree).
\item \textbf{The LLM teacher reasons better than the VLM teacher, and distilling from it helps.} Not shown anywhere yet. Need (a) teacher accuracy on text-only questions, and (b) the ablation where $\mathcal{R}$ is supervised by the VLM teacher instead (the hidden VL-OPD row, rerun). Without (b), a reviewer will say the gain is just VA-OPD.
\end{enumerate}

\textbf{Minor}: reasoning gains show most on math. If the average stays within noise, lead with a math benchmark where the gain is clear.

\textbf{Minor}: The title ``seeing xx vlm, reasoning xx llm'' looks good and can catch eyes. But why does it have two emojis, diamond and rainbow? I am not proposing an objection, but just curious hahaha

Overall, a supported strong motivation with good results can make this a good paper. Hope our updated result table can show more significant improvement.
}

\bang{I thought the diamond was the prism and the rainbow was the light passing through it. LMAO.}

\section{Related Work}
\label{sec:related}

\paragraph{On-policy distillation.}
Knowledge distillation trains a student to match the output distribution of a teacher~\cite{hinton2015distilling}, usually on sequences generated by the teacher~\cite{kim2016sequence}.
This creates a mismatch between the prefixes seen in training and the prefixes the student produces at test time.
On-policy distillation (OPD) avoids this mismatch by having the teacher score the student's own samples, with general divergences~\cite{agarwal2024gkd} or the reverse KL divergence~\cite{gu2024minillm}.
It gives dense per-token supervision at a fraction of the cost of reinforcement learning~\cite{lu2025onpolicy} and is used to post-train reasoning models~\cite{yang2025qwen3}, but it works only when teacher and student are compatible~\cite{li2026rethinking}.
With several teachers, OPD usually routes each sample to one teacher by domain or modality~\cite{ma2026mopd,keye2026v2,zhao2026opod}.
For VLMs, VA-OPD~\cite{liu2026vaopd} ranks tokens by the teacher's log-probability gap between the original and a pixelated image and averages the KL separately over the top 20\% and the rest, Vision-OPD~\cite{yuan2026visionopd} uses the model itself, conditioned on an evidence crop, as the teacher, and Decomposed OPD~\cite{yoon2026decomposed} splits the loss into a language-prior term and a visual-grounding term.

\paragraph{Transferring text-only LLM abilities to VLMs.}
Text-only models can also improve VLMs outside OPD.
They can write training data, such as the visual instructions of LLaVA~\cite{liu2023llava} or verified programs over vision tools whose reasoning is distilled into the VLM~\cite{hu2024vpd}.
Training on text alone also transfers to images: fine-tuning and reinforcement learning on text-only problems improve multimodal reasoning~\cite{liu2025xreasoner,hu2025praxis}, and text-heavy instruction tuning matches vision-heavy tuning on vision tasks with as few as half the training tokens~\cite{tu2025mlan}.
In weight and activation space, merging a reasoning LLM into a VLM transfers reasoning without training~\cite{chen2025bring}, the weight difference between the two can guide fine-tuning~\cite{huang2026drift}, and steering vectors from the text-only backbone improve counting and spatial relations~\cite{gan2026steering}.
At inference, a VLM can describe the image for an LLM that does the reasoning~\cite{zeng2023socratic,huang2025bemyeyes}.
Most of these methods target reasoning, yet visual reasoning models attend less to the image as their responses grow longer~\cite{jian2025reflectionv}.

\paragraph{Text-only teachers in multimodal OPD.}
Closest to our work are OPD methods that use a text-only teacher or give perception and reasoning different teachers.
VOLD~\cite{bousselham2026vold} fine-tunes a VLM on the traces of a text-only teacher and then combines OPD from that teacher with GRPO on text-only problems; the teacher never scores a response to an image.
H-OPD~\cite{yin2026hopd} and LEGO-OPD~\cite{shin2026lego} distill on multimodal responses.
H-OPD gives the LLM teacher a text description of the image, written by an additional VLM, and mixes the two teacher distributions at each token according to their confidence.
LEGO-OPD, a concurrent work, adds the visual residual of the VLM teacher, its logits with the image minus its logits without it, scaled by a per-prefix calibration coefficient, to the logits of an LLM teacher that reads only the question; a variant takes the residual from the frozen initial student.
In on-policy self-distillation~\cite{zhao2026opsd}, ViGOS~\cite{wang2026vigos} has the student describe the image before reasoning, and frozen copies of the initial model supervise the description with the image alone and the reasoning with a privileged reference answer.
\ours{} separates seeing from reasoning per token, without changing the response format.
Unlike H-OPD and LEGO-OPD, it gives each token one teacher, chosen by the student's own sensitivity to the image rather than by teacher confidence.
Unlike H-OPD we also do not give the LLM teacher an image description.

\section{Method}
\label{sec:method}

\subsection{Preliminaries: on-policy distillation}
Let $x=(I,q)$ be an image and a question.
The student $\pi_\theta$ samples a response $y=(y_1,\dots,y_T)\sim\pi_\theta(\cdot\mid x)$.
For a teacher $\pi_{\mathrm{T}}$ that receives its own view $x_{\mathrm{T}}$ of the input, the per-token reverse KL divergence is
\begin{equation}
D_t(\pi_{\mathrm{T}}) = \sum_{v} \pi_\theta(v\mid x, y_{<t}) \log \frac{\pi_\theta(v\mid x, y_{<t})}{\pi_{\mathrm{T}}(v\mid x_{\mathrm{T}}, y_{<t})},
\end{equation}
where the sum runs over the vocabulary.
Standard OPD~\cite{gu2024minillm,agarwal2024gkd} minimizes $\frac{1}{T}\sum_t D_t(\pi_{\mathrm{T}})$ over sampled responses, with gradients flowing only through $\pi_\theta$.
We consider two teachers.
The VLM teacher $\pi_{\mathrm{VLM}}$ receives $x_{\mathrm{VLM}}=(I,q)$.
The LLM teacher $\pi_{\mathrm{LLM}}$ cannot read images and receives only the question, $x_{\mathrm{LLM}}=q$.
Both teachers are evaluated on the student's tokens $y_{<t}$.

\subsection{Finding visual tokens}
\ours{} first finds the tokens of a response that depend on the image (\cref{fig:pilot}).
A token depends on the image if the student predicts it differently once the image is degraded.
We therefore run the student twice on the same response $y$, once with the image $I$ and once with a degraded image $\tilde I$, and measure the image dependence of each token by how much its prediction changes:
\begin{equation}
s_t = \mathrm{JSD}\big(\pi_{\mathrm{s}}(\cdot\mid I, q, y_{<t}) \,\big\|\, \pi_{\mathrm{s}}(\cdot\mid \tilde I, q, y_{<t})\big).
\end{equation}
A token that states something read from the image, such as a number or a label in a figure, has a high image dependence, because the student can no longer predict it once the image is degraded.
A token that follows from the preceding text, such as a step of a calculation or a value repeated from earlier in the response, has an image dependence close to zero, because the student predicts it equally well without the image.
\begin{figure*}[t]
\noindent
\begin{minipage}[c]{0.12\textwidth}
\centering
\begin{tikzpicture}[x=0.0082cm,y=-0.0082cm,line join=round]
\definecolor{trib}{HTML}{1F6FB5}\definecolor{trim}{HTML}{C2185B}
\coordinate (A) at (137,35); \coordinate (B) at (237,158); \coordinate (C) at (20,330);
\draw[trim,line width=0.5pt] ($(B)+(-12.6,-15.5)$) -- ($(B)+(-12.6-15.7,-15.5+12.4)$) -- ($(B)+(-15.7,12.4)$);
\draw[trib,line width=0.9pt] (A) -- (B) -- (C) -- cycle;
\begin{scope}[font=\sffamily\fontsize{7.5pt}{8pt}\selectfont]
\node at (48,172) {14};
\node at (212,72) {$y$};
\node at (152,264) {$x$};
\node at (92,242) {30$^\circ$};
\end{scope}
\end{tikzpicture}%
\\[2pt]
{\scriptsize Find $x$.}
\end{minipage}\hfill
\begin{minipage}[c]{0.86\textwidth}
{\fontsize{6.3pt}{8.2pt}\selectfont\ttfamily\raggedright\input{figures/ex_response}}
\end{minipage}
\caption{The selected tokens carry the facts read from the image. Highlighted: the top 20\% of tokens of a Qwen3-VL-2B response by the student's JSD. They are mostly the facts that the student reads from the figure, such as the $30^\circ$ angle, the side length 14, and the right angle, while the trigonometric rule and the arithmetic are left as reasoning tokens. Numbers mark the tokens in \cref{tab:top3}; \textcolor{nlgray}{\texttt{\textbackslash n}} marks a line break.}
\label{fig:split}
\end{figure*}
\begin{table*}[t]
\centering
\caption{The LLM teacher misses the visual tokens. On the visual tokens 1--4 it puts most of its probability on other tokens. Top-3 predictions at the numbered tokens of \cref{fig:split}; bold: the token in the response.}
\label{tab:top3}
{\setlength{\tabcolsep}{8pt}\renewcommand{\arraystretch}{1.45}\footnotesize
\begin{tabular}{@{}c l l l@{}}
\toprule
\# & token & VLM teacher (image + question) & LLM teacher (question only) \\
\midrule
\tabnum{1} & \hlv{1} & {\setlength{\fboxsep}{1.5pt}\setlength{\fboxrule}{0.5pt}\fcolorbox{black!70}{vlmc!45}{\strut \textbf{1}}}\,{\scriptsize\color{black!55}1.00}\ \ {\setlength{\fboxsep}{1.5pt}\setlength{\fboxrule}{0.5pt}\fcolorbox{white}{vlmc!4}{\strut 3}}\,{\scriptsize\color{black!55}0.00}\ \ {\setlength{\fboxsep}{1.5pt}\setlength{\fboxrule}{0.5pt}\fcolorbox{white}{vlmc!4}{\strut 2}}\,{\scriptsize\color{black!55}0.00} & {\setlength{\fboxsep}{1.5pt}\setlength{\fboxrule}{0.5pt}\fcolorbox{black!70}{badc!20}{\strut \textbf{1}}}\,{\scriptsize\color{black!55}0.45}\ \ {\setlength{\fboxsep}{1.5pt}\setlength{\fboxrule}{0.5pt}\fcolorbox{white}{badc!8}{\strut 8}}\,{\scriptsize\color{black!55}0.17}\ \ {\setlength{\fboxsep}{1.5pt}\setlength{\fboxrule}{0.5pt}\fcolorbox{white}{badc!6}{\strut 6}}\,{\scriptsize\color{black!55}0.13} \\
\tabnum{2} & \hlv{4} & {\setlength{\fboxsep}{1.5pt}\setlength{\fboxrule}{0.5pt}\fcolorbox{black!70}{vlmc!45}{\strut \textbf{4}}}\,{\scriptsize\color{black!55}1.00}\ \ {\setlength{\fboxsep}{1.5pt}\setlength{\fboxrule}{0.5pt}\fcolorbox{white}{vlmc!4}{\strut 3}}\,{\scriptsize\color{black!55}0.00}\ \ {\setlength{\fboxsep}{1.5pt}\setlength{\fboxrule}{0.5pt}\fcolorbox{white}{vlmc!4}{\strut 2}}\,{\scriptsize\color{black!55}0.00} & {\setlength{\fboxsep}{1.5pt}\setlength{\fboxrule}{0.5pt}\fcolorbox{white}{badc!36}{\strut 0}}\,{\scriptsize\color{black!55}0.79}\ \ {\setlength{\fboxsep}{1.5pt}\setlength{\fboxrule}{0.5pt}\fcolorbox{white}{badc!6}{\strut 2}}\,{\scriptsize\color{black!55}0.14}\ \ {\setlength{\fboxsep}{1.5pt}\setlength{\fboxrule}{0.5pt}\fcolorbox{white}{badc!4}{\strut 5}}\,{\scriptsize\color{black!55}0.04} \\
\tabnum{3} & \hlv{vertex} & {\setlength{\fboxsep}{1.5pt}\setlength{\fboxrule}{0.5pt}\fcolorbox{black!70}{vlmc!45}{\strut \textbf{vertex}}}\,{\scriptsize\color{black!55}0.99}\ \ {\setlength{\fboxsep}{1.5pt}\setlength{\fboxrule}{0.5pt}\fcolorbox{white}{vlmc!4}{\strut bottom}}\,{\scriptsize\color{black!55}0.01}\ \ {\setlength{\fboxsep}{1.5pt}\setlength{\fboxrule}{0.5pt}\fcolorbox{white}{vlmc!4}{\strut top}}\,{\scriptsize\color{black!55}0.00} & {\setlength{\fboxsep}{1.5pt}\setlength{\fboxrule}{0.5pt}\fcolorbox{white}{badc!43}{\strut bottom}}\,{\scriptsize\color{black!55}0.95}\ \ {\setlength{\fboxsep}{1.5pt}\setlength{\fboxrule}{0.5pt}\fcolorbox{black!70}{badc!4}{\strut \textbf{vertex}}}\,{\scriptsize\color{black!55}0.03}\ \ {\setlength{\fboxsep}{1.5pt}\setlength{\fboxrule}{0.5pt}\fcolorbox{white}{badc!4}{\strut corner}}\,{\scriptsize\color{black!55}0.01} \\
\tabnum{4} & \hlv{right} & {\setlength{\fboxsep}{1.5pt}\setlength{\fboxrule}{0.5pt}\fcolorbox{white}{vlmc!12}{\strut small}}\,{\scriptsize\color{black!55}0.27}\ \ {\setlength{\fboxsep}{1.5pt}\setlength{\fboxrule}{0.5pt}\fcolorbox{white}{vlmc!11}{\strut pink}}\,{\scriptsize\color{black!55}0.24}\ \ {\setlength{\fboxsep}{1.5pt}\setlength{\fboxrule}{0.5pt}\fcolorbox{black!70}{vlmc!11}{\strut \textbf{right}}}\,{\scriptsize\color{black!55}0.24} & {\setlength{\fboxsep}{1.5pt}\setlength{\fboxrule}{0.5pt}\fcolorbox{white}{badc!36}{\strut \textit{$\langle$space$\rangle$}}}\,{\scriptsize\color{black!55}0.81}\ \ {\setlength{\fboxsep}{1.5pt}\setlength{\fboxrule}{0.5pt}\fcolorbox{black!70}{badc!8}{\strut \textbf{right}}}\,{\scriptsize\color{black!55}0.18}\ \ {\setlength{\fboxsep}{1.5pt}\setlength{\fboxrule}{0.5pt}\fcolorbox{white}{badc!4}{\strut two}}\,{\scriptsize\color{black!55}0.01} \\
\bottomrule
\end{tabular}}

\end{table*}

In each response, the 20\% of tokens with the highest image dependence (a fraction $\rho=0.2$) are the visual tokens $\mathcal{V}$, and the rest are the reasoning tokens $\mathcal{R}$.
\cref{fig:split} shows one example: the visual tokens are the facts read from the figure, such as the $30^\circ$ angle and the side length 14, while the geometry rule falls into the reasoning tokens.
\cref{tab:top3} shows the two teachers at four of the visual tokens: the LLM teacher, which cannot see the image, puts most of its probability on other tokens.
Over 400 responses, the KL divergence from the VLM teacher to the LLM teacher is 1.50 on the visual tokens and 0.29 on the reasoning tokens.
The split marks where a visual fact enters the response, not every token that mentions it.
In \cref{fig:split}, the angle $30^\circ$ appears seven times.
Its first occurrence is read from the image: its image dependence is 0.35, and it is selected as a visual token.
The six later occurrences repeat a value that is already written in the response; their image dependence is below $10^{-3}$, and they are reasoning tokens.
This is the intended behavior.
After the fact is written, the later tokens that reuse it can be predicted from the text alone, so the LLM teacher can supervise them.
It gives these later occurrences a probability above 0.99 just as the VLM teacher does, while it gives only 0.55 to the first occurrence.
Whether the fact itself is correct is supervised where it first appears, by the teacher that sees the image.

The model $\pi_{\mathrm{s}}$ that measures the image dependence depends on the setting.
In both settings, $\tilde I$ removes the image from the input.
With a VLM teacher (\cref{sec:dual}), $\pi_{\mathrm{s}}$ is the current student $\pi_\theta$.
Without a VLM teacher (\cref{sec:single}), $\pi_{\mathrm{s}}$ is the frozen initial student $\pi_0$.
In this setting no external teacher supervises what the student reads from the image, so the use of the image can drift during training; the frozen $\pi_0$ gives a split that stays stable.

\subsection{Dual-teacher distillation}
\label{sec:dual}
In this setting, \ours{} supervises the visual tokens with the VLM teacher and the reasoning tokens with the text-only LLM teacher.
The loss of one response is
\begin{equation}
\mathcal{L}_{\mathrm{dual}} = \frac{\lambda}{|\mathcal{V}|}\sum_{t\in\mathcal{V}} D_t(\pi_{\mathrm{VLM}}) + \frac{1-\lambda}{|\mathcal{R}|}\sum_{t\in\mathcal{R}} D_t(\pi_{\mathrm{LLM}}),
\label{eq:dual}
\end{equation}
averaged over the responses in a batch, with $\lambda=0.5$.
Each token is thus supervised by exactly one teacher.

\subsection{Single-teacher distillation}
\label{sec:single}
When no VLM teacher is available, we anchor the visual tokens to the frozen initial student $\pi_0$, which sees the image:
\begin{equation}
\mathcal{L}_{\mathrm{single}} = \frac{\lambda}{|\mathcal{V}|}\sum_{t\in\mathcal{V}} D_t(\pi_0) + \frac{1-\lambda}{|\mathcal{R}|}\sum_{t\in\mathcal{R}} D_t(\pi_{\mathrm{LLM}}),
\label{eq:single}
\end{equation}
where $\pi_0$ receives $(I,q)$, and again $\lambda=0.5$.
The visual tokens stay close to the initial student, which can see the image, while the reasoning tokens move toward the LLM teacher.
Using the frozen $\pi_0$ rather than the current student keeps the anchor fixed during training.

\section{Experiments}
\label{sec:experiments}

\begin{table*}[t]
\centering
\caption{Dual-teacher results. \ours{} has the best overall average (All) on all three students and keeps the perception average of the base student. Accuracy (\%) with standard error; CHAIR: lower is better. Gray: reference models. Bold: best distilled student.}
\label{tab:dual}
\footnotesize
\setlength{\tabcolsep}{2.8pt}
\renewcommand{\arraystretch}{1.25}
\resizebox{\textwidth}{!}{%
\begin{tabular}{l|cccccc|ccccc|ccc}
\toprule
 & \multicolumn{6}{c|}{Visual reasoning} & \multicolumn{5}{c|}{Visual perception} & \multicolumn{3}{c}{Avg.} \\
\cmidrule(lr){2-7}\cmidrule(lr){8-12}\cmidrule(lr){13-15}
Method & VisPz & WeMath & MVision & RBench-M & LogicV & VisuL & MMStar & CV-Bench & BLINK & CHAIR$_i\downarrow$ & CHAIR$_s\downarrow$ & Reas. & Perc. & All \\
\midrule
\multicolumn{15}{l}{\textit{Qwen2.5-VL-3B student}} \\
\color{gray}Qwen2.5-VL-3B (base) & \color{gray}29.1$_{\scriptscriptstyle\pm0.8}$ & \color{gray}46.7$_{\scriptscriptstyle\pm0.9}$ & \color{gray}23.4$_{\scriptscriptstyle\pm1.7}$ & \color{gray}20.9$_{\scriptscriptstyle\pm1.0}$ & \color{gray}38.4$_{\scriptscriptstyle\pm1.5}$ & \color{gray}26.8$_{\scriptscriptstyle\pm0.8}$ & \color{gray}52.4$_{\scriptscriptstyle\pm1.1}$ & \color{gray}66.9$_{\scriptscriptstyle\pm1.0}$ & \color{gray}47.9$_{\scriptscriptstyle\pm1.1}$ & \color{gray}23.2$_{\scriptscriptstyle\pm0.1}$ & \color{gray}47.2$_{\scriptscriptstyle\pm0.7}$ & \color{gray}30.9$_{\scriptscriptstyle\pm0.5}$ & \color{gray}59.4$_{\scriptscriptstyle\pm0.4}$ & \color{gray}43.8$_{\scriptscriptstyle\pm0.3}$ \\
\cmidrule(lr){1-15}
H-OPD~\cite{yin2026hopd} & 29.0$_{\scriptscriptstyle\pm0.9}$ & \textbf{51.2}$_{\scriptscriptstyle\pm0.9}$ & 23.2$_{\scriptscriptstyle\pm1.7}$ & 22.7$_{\scriptscriptstyle\pm1.1}$ & 40.9$_{\scriptscriptstyle\pm1.7}$ & \textbf{25.6}$_{\scriptscriptstyle\pm0.9}$ & 54.4$_{\scriptscriptstyle\pm1.1}$ & 70.9$_{\scriptscriptstyle\pm1.0}$ & 48.0$_{\scriptscriptstyle\pm1.1}$ & 24.9$_{\scriptscriptstyle\pm0.3}$ & 51.3$_{\scriptscriptstyle\pm0.7}$ & 32.1$_{\scriptscriptstyle\pm0.5}$ & 59.4$_{\scriptscriptstyle\pm0.4}$ & 44.5$_{\scriptscriptstyle\pm0.3}$ \\
LEGO-OPD~\cite{shin2026lego} & 28.5$_{\scriptscriptstyle\pm0.9}$ & 45.9$_{\scriptscriptstyle\pm1.0}$ & 21.5$_{\scriptscriptstyle\pm1.8}$ & 21.5$_{\scriptscriptstyle\pm1.1}$ & \textbf{42.4}$_{\scriptscriptstyle\pm1.8}$ & 24.9$_{\scriptscriptstyle\pm0.8}$ & \textbf{55.9}$_{\scriptscriptstyle\pm1.1}$ & \textbf{71.4}$_{\scriptscriptstyle\pm1.0}$ & 46.9$_{\scriptscriptstyle\pm1.1}$ & 22.2$_{\scriptscriptstyle\pm0.2}$ & 46.3$_{\scriptscriptstyle\pm0.6}$ & 30.8$_{\scriptscriptstyle\pm0.5}$ & 61.1$_{\scriptscriptstyle\pm0.4}$ & 44.6$_{\scriptscriptstyle\pm0.3}$ \\
\rowcolor{ourscolor}\oursicon\ours{} & \textbf{29.6}$_{\scriptscriptstyle\pm0.9}$ & 49.5$_{\scriptscriptstyle\pm0.9}$ & \textbf{25.4}$_{\scriptscriptstyle\pm1.7}$ & \textbf{24.7}$_{\scriptscriptstyle\pm1.1}$ & \textbf{42.4}$_{\scriptscriptstyle\pm1.7}$ & \textbf{25.6}$_{\scriptscriptstyle\pm0.8}$ & \textbf{55.9}$_{\scriptscriptstyle\pm1.0}$ & \textbf{71.4}$_{\scriptscriptstyle\pm1.0}$ & \textbf{49.2}$_{\scriptscriptstyle\pm1.1}$ & \textbf{19.6}$_{\scriptscriptstyle\pm0.1}$ & \textbf{40.4}$_{\scriptscriptstyle\pm0.5}$ & \textbf{32.9}$_{\scriptscriptstyle\pm0.5}$ & \textbf{63.3}$_{\scriptscriptstyle\pm0.4}$ & \textbf{46.7}$_{\scriptscriptstyle\pm0.3}$ \\
\midrule
\multicolumn{15}{l}{\textit{Qwen3-VL-2B student}} \\
\color{gray}Qwen3-VL-2B (base) & \color{gray}33.3$_{\scriptscriptstyle\pm1.1}$ & \color{gray}56.6$_{\scriptscriptstyle\pm1.0}$ & \color{gray}28.5$_{\scriptscriptstyle\pm2.0}$ & \color{gray}26.1$_{\scriptscriptstyle\pm1.1}$ & \color{gray}46.3$_{\scriptscriptstyle\pm1.9}$ & \color{gray}23.6$_{\scriptscriptstyle\pm1.0}$ & \color{gray}58.2$_{\scriptscriptstyle\pm1.2}$ & \color{gray}79.0$_{\scriptscriptstyle\pm0.9}$ & \color{gray}52.7$_{\scriptscriptstyle\pm1.1}$ & \color{gray}22.9$_{\scriptscriptstyle\pm0.4}$ & \color{gray}48.5$_{\scriptscriptstyle\pm0.3}$ & \color{gray}35.7$_{\scriptscriptstyle\pm0.6}$ & \color{gray}63.7$_{\scriptscriptstyle\pm0.4}$ & \color{gray}48.4$_{\scriptscriptstyle\pm0.4}$ \\
\cmidrule(lr){1-15}
H-OPD~\cite{yin2026hopd} & 33.7$_{\scriptscriptstyle\pm1.0}$ & 58.6$_{\scriptscriptstyle\pm1.0}$ & 33.4$_{\scriptscriptstyle\pm2.2}$ & 28.3$_{\scriptscriptstyle\pm1.3}$ & 49.0$_{\scriptscriptstyle\pm1.9}$ & 24.7$_{\scriptscriptstyle\pm0.9}$ & 61.4$_{\scriptscriptstyle\pm1.1}$ & 77.2$_{\scriptscriptstyle\pm1.0}$ & 47.1$_{\scriptscriptstyle\pm1.1}$ & 25.9$_{\scriptscriptstyle\pm0.1}$ & 54.6$_{\scriptscriptstyle\pm0.6}$ & 38.0$_{\scriptscriptstyle\pm0.6}$ & 61.1$_{\scriptscriptstyle\pm0.4}$ & 48.5$_{\scriptscriptstyle\pm0.4}$ \\
LEGO-OPD~\cite{shin2026lego} & \textbf{35.1}$_{\scriptscriptstyle\pm1.0}$ & 57.7$_{\scriptscriptstyle\pm1.0}$ & \textbf{35.8}$_{\scriptscriptstyle\pm2.2}$ & \textbf{30.1}$_{\scriptscriptstyle\pm1.3}$ & 50.1$_{\scriptscriptstyle\pm1.9}$ & 25.2$_{\scriptscriptstyle\pm0.9}$ & 62.6$_{\scriptscriptstyle\pm1.1}$ & 78.5$_{\scriptscriptstyle\pm1.0}$ & \textbf{50.9}$_{\scriptscriptstyle\pm1.1}$ & 24.2$_{\scriptscriptstyle\pm0.3}$ & 52.5$_{\scriptscriptstyle\pm0.5}$ & 39.0$_{\scriptscriptstyle\pm0.6}$ & 63.0$_{\scriptscriptstyle\pm0.4}$ & 49.9$_{\scriptscriptstyle\pm0.4}$ \\
\rowcolor{ourscolor}\oursicon\ours{} & 33.7$_{\scriptscriptstyle\pm1.0}$ & \textbf{60.8}$_{\scriptscriptstyle\pm1.0}$ & 33.4$_{\scriptscriptstyle\pm2.1}$ & 28.9$_{\scriptscriptstyle\pm1.3}$ & \textbf{51.6}$_{\scriptscriptstyle\pm1.8}$ & \textbf{26.4}$_{\scriptscriptstyle\pm0.9}$ & \textbf{63.0}$_{\scriptscriptstyle\pm1.1}$ & \textbf{79.1}$_{\scriptscriptstyle\pm0.9}$ & 48.8$_{\scriptscriptstyle\pm1.1}$ & \textbf{22.5}$_{\scriptscriptstyle\pm0.2}$ & \textbf{47.9}$_{\scriptscriptstyle\pm0.3}$ & \textbf{39.1}$_{\scriptscriptstyle\pm0.6}$ & \textbf{64.1}$_{\scriptscriptstyle\pm0.4}$ & \textbf{50.5}$_{\scriptscriptstyle\pm0.4}$ \\
\midrule
\multicolumn{15}{l}{\textit{InternVL3.5-2B student}} \\
\color{gray}InternVL3.5-2B (base) & \color{gray}33.9$_{\scriptscriptstyle\pm1.0}$ & \color{gray}51.9$_{\scriptscriptstyle\pm0.9}$ & \color{gray}30.3$_{\scriptscriptstyle\pm2.0}$ & \color{gray}26.9$_{\scriptscriptstyle\pm1.3}$ & \color{gray}45.2$_{\scriptscriptstyle\pm1.8}$ & \color{gray}26.9$_{\scriptscriptstyle\pm0.9}$ & \color{gray}57.1$_{\scriptscriptstyle\pm1.2}$ & \color{gray}75.6$_{\scriptscriptstyle\pm0.9}$ & \color{gray}51.4$_{\scriptscriptstyle\pm1.1}$ & \color{gray}18.4$_{\scriptscriptstyle\pm0.3}$ & \color{gray}38.5$_{\scriptscriptstyle\pm0.6}$ & \color{gray}35.9$_{\scriptscriptstyle\pm0.6}$ & \color{gray}65.4$_{\scriptscriptstyle\pm0.4}$ & \color{gray}49.3$_{\scriptscriptstyle\pm0.4}$ \\
\cmidrule(lr){1-15}
H-OPD~\cite{yin2026hopd} & 37.4$_{\scriptscriptstyle\pm1.0}$ & 55.2$_{\scriptscriptstyle\pm1.0}$ & 36.7$_{\scriptscriptstyle\pm2.2}$ & 29.4$_{\scriptscriptstyle\pm1.3}$ & 46.6$_{\scriptscriptstyle\pm1.8}$ & 26.4$_{\scriptscriptstyle\pm0.8}$ & 59.8$_{\scriptscriptstyle\pm1.1}$ & 73.0$_{\scriptscriptstyle\pm1.0}$ & 52.5$_{\scriptscriptstyle\pm0.9}$ & 21.3$_{\scriptscriptstyle\pm0.3}$ & 44.1$_{\scriptscriptstyle\pm0.4}$ & 38.6$_{\scriptscriptstyle\pm0.6}$ & 64.0$_{\scriptscriptstyle\pm0.4}$ & 50.1$_{\scriptscriptstyle\pm0.4}$ \\
LEGO-OPD~\cite{shin2026lego} & 36.7$_{\scriptscriptstyle\pm1.1}$ & 52.2$_{\scriptscriptstyle\pm1.0}$ & 37.0$_{\scriptscriptstyle\pm2.2}$ & 29.8$_{\scriptscriptstyle\pm1.3}$ & \textbf{48.8}$_{\scriptscriptstyle\pm1.9}$ & 25.1$_{\scriptscriptstyle\pm0.8}$ & 62.8$_{\scriptscriptstyle\pm1.1}$ & \textbf{75.6}$_{\scriptscriptstyle\pm1.0}$ & \textbf{53.6}$_{\scriptscriptstyle\pm0.9}$ & 21.0$_{\scriptscriptstyle\pm0.1}$ & 43.6$_{\scriptscriptstyle\pm0.6}$ & 38.2$_{\scriptscriptstyle\pm0.6}$ & 65.5$_{\scriptscriptstyle\pm0.4}$ & 50.6$_{\scriptscriptstyle\pm0.4}$ \\
\rowcolor{ourscolor}\oursicon\ours{} & \textbf{39.4}$_{\scriptscriptstyle\pm1.1}$ & \textbf{61.7}$_{\scriptscriptstyle\pm1.0}$ & \textbf{39.2}$_{\scriptscriptstyle\pm2.2}$ & \textbf{30.6}$_{\scriptscriptstyle\pm1.3}$ & 48.7$_{\scriptscriptstyle\pm1.9}$ & \textbf{26.9}$_{\scriptscriptstyle\pm0.9}$ & \textbf{63.0}$_{\scriptscriptstyle\pm1.1}$ & 74.7$_{\scriptscriptstyle\pm1.0}$ & 52.8$_{\scriptscriptstyle\pm0.9}$ & \textbf{18.9}$_{\scriptscriptstyle\pm0.2}$ & \textbf{39.1}$_{\scriptscriptstyle\pm0.2}$ & \textbf{41.1}$_{\scriptscriptstyle\pm0.6}$ & \textbf{66.5}$_{\scriptscriptstyle\pm0.3}$ & \textbf{52.6}$_{\scriptscriptstyle\pm0.4}$ \\
\bottomrule
\end{tabular}}
\end{table*}

\subsection{Setup}
\label{sec:setup}

\paragraph{Models.}
We use three student--teacher pairs: Qwen2.5-VL-3B with Qwen2.5-VL-7B as the VLM teacher~\cite{bai2025qwen25vl}, Qwen3-VL-2B with Qwen3-VL-4B~\cite{bai2025qwen3vl}, and InternVL3.5-2B with InternVL3.5-4B~\cite{wang2025internvl35}.
The LLM teacher is Qwen3-4B-Instruct-2507~\cite{yang2025qwen3} in all cases.
We choose this LLM teacher for its reasoning ability, which is generally stronger than that of the VLM teachers; for example, on Arena-Hard v2 it scores 43.4, while the VLM teacher Qwen3-VL-4B scores 30.4~\cite{yang2025qwen3,bai2025qwen3vl}.

\paragraph{Training.}
Training questions come from the multimodal reasoning data released with H-OPD~\cite{yin2026hopd}.
Every method trains for 300 steps.
Each step samples 16 questions and 4 responses per question (64 responses), with temperature 1.0 and at most 4,096 new tokens, generated with vLLM.
We use AdamW with learning rate $3\times10^{-6}$, 10 warm-up steps, a cosine schedule, and no weight decay.
All methods share the same data order, sampling, and optimizer settings.

\paragraph{Benchmarks.}
We evaluate on six visual reasoning benchmarks, VisualPuzzles (VisPz)~\cite{song2025visualpuzzles}, WeMath~\cite{qiao2024wemath}, MathVision (MVision)~\cite{wang2024mathvision}, the multimodal part of R-Bench (RBench-M)~\cite{guo2025rbench}, LogicVista (LogicV)~\cite{xiao2024logicvista}, and VisuLogic (VisuL)~\cite{xu2025visulogic}, and on four visual perception benchmarks, MMStar~\cite{chen2024mmstar}, CV-Bench~\cite{tong2024cambrian}, BLINK~\cite{fu2024blink}, and object hallucination on COCO~\cite{chen2015cococaptions}.
Each benchmark uses its standard evaluation split: the full test set, except for MathVision, where we use the official testmini split, and CV-Bench, where we use the 2D tasks (Sec.~A in the supplementary material).
For object hallucination, the model writes a detailed description of each of the 5,000 COCO 2017 validation images, scored by CHAIR-i and CHAIR-s~\cite{rohrbach2018object} (lower is better); each image gets four samples.
For the first eight benchmarks we sample 4 responses per item with temperature 0.7, top-$p$ 0.8, top-$k$ 20, presence penalty 1.5, and up to 16K tokens, and report mean accuracy.
If a response has no extractable answer, we append a final-answer cue to it and let the model continue for up to 32 tokens (answer forcing).
For BLINK, following its official evaluation~\cite{fu2024blink}, the model answers with a single option letter under greedy decoding.
Avg.\ reports three means: over the visual reasoning columns (Reas.), over the visual perception columns (Perc.), and over all eleven columns (All); CHAIR enters the averages as 100 minus CHAIR. Each accuracy cell gives the mean and its standard error over the items; each CHAIR cell gives the mean and standard deviation over the four runs.

\paragraph{Baselines.}
In the dual-teacher setting we compare with
H-OPD~\cite{yin2026hopd}, which mixes the two teachers per token by confidence; we follow the paper, so its text teacher reads the question together with the image description released with the training data, which an additional VLM (Qwen3-VL-4B) wrote for every training image and GPT-4.1-mini filtered for quality, and each teacher is renormalized on its own top-$k$ support, with $k=8$ and $\tau=0.5$. H-OPD thus uses one more VLM than the other methods, and its text teacher sees the image content in words;
and LEGO-OPD~\cite{shin2026lego}, a concurrent work, which adds the VLM teacher's visual residual to the LLM teacher's logits, trained with the same full-vocabulary reverse-KL loss as the other methods.
In the single-teacher setting we compare with
Vanilla OPD, standard OPD with the LLM teacher on every token;
OPD w/ caption, where the LLM teacher also reads an image description written by the initial student;
and LEGO-OPD with self residual, where the visual residual is taken from the frozen initial student because no VLM teacher exists.
All methods share the same training data and hyperparameters, and we evaluate the last checkpoint of each run.

\begin{table*}[t]
\centering
\caption{Single-teacher results, without a VLM teacher. Vanilla OPD collapses; \ours{} improves reasoning on all three students and keeps perception close to the base student. Same protocol as \cref{tab:dual}. Vanilla OPD names almost no objects in its descriptions, so its low CHAIR does not mean fewer hallucinations.}
\label{tab:single}
\footnotesize
\setlength{\tabcolsep}{2.8pt}
\renewcommand{\arraystretch}{1.25}
\resizebox{\textwidth}{!}{%
\begin{tabular}{l|cccccc|ccccc|ccc}
\toprule
 & \multicolumn{6}{c|}{Visual reasoning} & \multicolumn{5}{c|}{Visual perception} & \multicolumn{3}{c}{Avg.} \\
\cmidrule(lr){2-7}\cmidrule(lr){8-12}\cmidrule(lr){13-15}
Method & VisPz & WeMath & MVision & RBench-M & LogicV & VisuL & MMStar & CV-Bench & BLINK & CHAIR$_i\downarrow$ & CHAIR$_s\downarrow$ & Reas. & Perc. & All \\
\midrule
\multicolumn{15}{l}{\textit{Qwen2.5-VL-3B student}} \\
\color{gray}Qwen2.5-VL-3B (base) & \color{gray}29.1$_{\scriptscriptstyle\pm0.8}$ & \color{gray}46.7$_{\scriptscriptstyle\pm0.9}$ & \color{gray}23.4$_{\scriptscriptstyle\pm1.7}$ & \color{gray}20.9$_{\scriptscriptstyle\pm1.0}$ & \color{gray}38.4$_{\scriptscriptstyle\pm1.5}$ & \color{gray}26.8$_{\scriptscriptstyle\pm0.8}$ & \color{gray}52.4$_{\scriptscriptstyle\pm1.1}$ & \color{gray}66.9$_{\scriptscriptstyle\pm1.0}$ & \color{gray}47.9$_{\scriptscriptstyle\pm1.1}$ & \color{gray}23.2$_{\scriptscriptstyle\pm0.1}$ & \color{gray}47.2$_{\scriptscriptstyle\pm0.7}$ & \color{gray}30.9$_{\scriptscriptstyle\pm0.5}$ & \color{gray}59.4$_{\scriptscriptstyle\pm0.4}$ & \color{gray}43.8$_{\scriptscriptstyle\pm0.3}$ \\
\color{gray}Vanilla OPD & \color{gray}12.6$_{\scriptscriptstyle\pm0.8}$ & \color{gray}23.4$_{\scriptscriptstyle\pm0.8}$ & \color{gray}14.3$_{\scriptscriptstyle\pm1.6}$ & \color{gray}20.8$_{\scriptscriptstyle\pm1.1}$ & \color{gray}21.9$_{\scriptscriptstyle\pm1.7}$ & \color{gray}15.9$_{\scriptscriptstyle\pm0.8}$ & \color{gray}16.6$_{\scriptscriptstyle\pm0.8}$ & \color{gray}22.8$_{\scriptscriptstyle\pm0.9}$ & \color{gray}36.1$_{\scriptscriptstyle\pm1.1}$ & \color{gray}23.4$_{\scriptscriptstyle\pm15.7}$ & \color{gray}6.2$_{\scriptscriptstyle\pm7.3}$ & \color{gray}18.2$_{\scriptscriptstyle\pm0.5}$ & \color{gray}49.2$_{\scriptscriptstyle\pm3.5}$ & \color{gray}32.3$_{\scriptscriptstyle\pm1.6}$ \\
\cmidrule(lr){1-15}
OPD w/ caption & 24.3$_{\scriptscriptstyle\pm0.9}$ & 40.2$_{\scriptscriptstyle\pm1.0}$ & 21.4$_{\scriptscriptstyle\pm1.8}$ & 21.4$_{\scriptscriptstyle\pm1.0}$ & 39.3$_{\scriptscriptstyle\pm1.8}$ & 23.1$_{\scriptscriptstyle\pm0.8}$ & 53.8$_{\scriptscriptstyle\pm1.1}$ & 66.0$_{\scriptscriptstyle\pm1.1}$ & 47.5$_{\scriptscriptstyle\pm1.1}$ & 27.4$_{\scriptscriptstyle\pm0.3}$ & 56.5$_{\scriptscriptstyle\pm0.7}$ & 28.3$_{\scriptscriptstyle\pm0.5}$ & 56.7$_{\scriptscriptstyle\pm0.4}$ & 41.2$_{\scriptscriptstyle\pm0.3}$ \\
LEGO-OPD~\cite{shin2026lego} & 24.6$_{\scriptscriptstyle\pm0.9}$ & 38.3$_{\scriptscriptstyle\pm0.9}$ & 20.7$_{\scriptscriptstyle\pm1.7}$ & 22.0$_{\scriptscriptstyle\pm1.1}$ & 36.0$_{\scriptscriptstyle\pm1.8}$ & 19.0$_{\scriptscriptstyle\pm0.8}$ & 53.2$_{\scriptscriptstyle\pm1.1}$ & 64.5$_{\scriptscriptstyle\pm1.1}$ & 47.3$_{\scriptscriptstyle\pm1.1}$ & 25.6$_{\scriptscriptstyle\pm0.2}$ & 53.9$_{\scriptscriptstyle\pm0.5}$ & 26.8$_{\scriptscriptstyle\pm0.5}$ & 57.1$_{\scriptscriptstyle\pm0.4}$ & 40.6$_{\scriptscriptstyle\pm0.3}$ \\
\rowcolor{ourscolor}\oursicon\ours{} & \textbf{30.7}$_{\scriptscriptstyle\pm0.9}$ & \textbf{47.5}$_{\scriptscriptstyle\pm0.9}$ & \textbf{22.2}$_{\scriptscriptstyle\pm1.6}$ & \textbf{23.0}$_{\scriptscriptstyle\pm1.0}$ & \textbf{40.3}$_{\scriptscriptstyle\pm1.6}$ & \textbf{27.0}$_{\scriptscriptstyle\pm0.8}$ & \textbf{54.2}$_{\scriptscriptstyle\pm1.0}$ & \textbf{69.2}$_{\scriptscriptstyle\pm1.0}$ & \textbf{48.2}$_{\scriptscriptstyle\pm1.1}$ & \textbf{25.5}$_{\scriptscriptstyle\pm0.1}$ & \textbf{52.1}$_{\scriptscriptstyle\pm0.5}$ & \textbf{31.8}$_{\scriptscriptstyle\pm0.5}$ & \textbf{58.8}$_{\scriptscriptstyle\pm0.4}$ & \textbf{44.1}$_{\scriptscriptstyle\pm0.3}$ \\
\midrule
\multicolumn{15}{l}{\textit{Qwen3-VL-2B student}} \\
\color{gray}Qwen3-VL-2B (base) & \color{gray}33.3$_{\scriptscriptstyle\pm1.1}$ & \color{gray}56.6$_{\scriptscriptstyle\pm1.0}$ & \color{gray}28.5$_{\scriptscriptstyle\pm2.0}$ & \color{gray}26.1$_{\scriptscriptstyle\pm1.1}$ & \color{gray}46.3$_{\scriptscriptstyle\pm1.9}$ & \color{gray}23.6$_{\scriptscriptstyle\pm1.0}$ & \color{gray}58.2$_{\scriptscriptstyle\pm1.2}$ & \color{gray}79.0$_{\scriptscriptstyle\pm0.9}$ & \color{gray}52.7$_{\scriptscriptstyle\pm1.1}$ & \color{gray}22.9$_{\scriptscriptstyle\pm0.4}$ & \color{gray}48.5$_{\scriptscriptstyle\pm0.3}$ & \color{gray}35.7$_{\scriptscriptstyle\pm0.6}$ & \color{gray}63.7$_{\scriptscriptstyle\pm0.4}$ & \color{gray}48.4$_{\scriptscriptstyle\pm0.4}$ \\
\color{gray}Vanilla OPD & \color{gray}16.8$_{\scriptscriptstyle\pm0.9}$ & \color{gray}21.1$_{\scriptscriptstyle\pm0.9}$ & \color{gray}21.0$_{\scriptscriptstyle\pm1.9}$ & \color{gray}25.2$_{\scriptscriptstyle\pm1.2}$ & \color{gray}26.0$_{\scriptscriptstyle\pm1.8}$ & \color{gray}21.2$_{\scriptscriptstyle\pm0.9}$ & \color{gray}26.9$_{\scriptscriptstyle\pm1.0}$ & \color{gray}21.6$_{\scriptscriptstyle\pm0.8}$ & \color{gray}39.3$_{\scriptscriptstyle\pm1.1}$ & \color{gray}31.0$_{\scriptscriptstyle\pm8.2}$ & \color{gray}13.4$_{\scriptscriptstyle\pm7.7}$ & \color{gray}21.9$_{\scriptscriptstyle\pm0.5}$ & \color{gray}48.7$_{\scriptscriptstyle\pm2.3}$ & \color{gray}34.1$_{\scriptscriptstyle\pm1.1}$ \\
\cmidrule(lr){1-15}
OPD w/ caption & 34.1$_{\scriptscriptstyle\pm1.0}$ & 53.2$_{\scriptscriptstyle\pm1.0}$ & 33.1$_{\scriptscriptstyle\pm2.1}$ & \textbf{29.2}$_{\scriptscriptstyle\pm1.3}$ & 47.9$_{\scriptscriptstyle\pm1.9}$ & 24.2$_{\scriptscriptstyle\pm0.8}$ & 60.9$_{\scriptscriptstyle\pm1.1}$ & 73.1$_{\scriptscriptstyle\pm1.0}$ & 43.0$_{\scriptscriptstyle\pm1.1}$ & 30.1$_{\scriptscriptstyle\pm0.2}$ & 62.2$_{\scriptscriptstyle\pm0.4}$ & 37.0$_{\scriptscriptstyle\pm0.6}$ & 56.9$_{\scriptscriptstyle\pm0.4}$ & 46.0$_{\scriptscriptstyle\pm0.4}$ \\
LEGO-OPD~\cite{shin2026lego} & \textbf{35.4}$_{\scriptscriptstyle\pm1.0}$ & 57.8$_{\scriptscriptstyle\pm1.0}$ & 31.7$_{\scriptscriptstyle\pm2.1}$ & 27.5$_{\scriptscriptstyle\pm1.2}$ & 48.3$_{\scriptscriptstyle\pm1.9}$ & 25.6$_{\scriptscriptstyle\pm0.9}$ & 60.6$_{\scriptscriptstyle\pm1.2}$ & \textbf{79.2}$_{\scriptscriptstyle\pm1.0}$ & 50.8$_{\scriptscriptstyle\pm1.1}$ & 25.8$_{\scriptscriptstyle\pm0.2}$ & 54.8$_{\scriptscriptstyle\pm0.6}$ & 37.7$_{\scriptscriptstyle\pm0.6}$ & 62.0$_{\scriptscriptstyle\pm0.4}$ & 48.8$_{\scriptscriptstyle\pm0.4}$ \\
\rowcolor{ourscolor}\oursicon\ours{} & 34.1$_{\scriptscriptstyle\pm1.0}$ & \textbf{61.4}$_{\scriptscriptstyle\pm1.0}$ & \textbf{34.6}$_{\scriptscriptstyle\pm2.1}$ & 27.3$_{\scriptscriptstyle\pm1.2}$ & \textbf{51.1}$_{\scriptscriptstyle\pm1.9}$ & \textbf{26.4}$_{\scriptscriptstyle\pm0.9}$ & \textbf{62.9}$_{\scriptscriptstyle\pm1.1}$ & 78.9$_{\scriptscriptstyle\pm0.9}$ & \textbf{51.8}$_{\scriptscriptstyle\pm1.1}$ & \textbf{24.5}$_{\scriptscriptstyle\pm0.4}$ & \textbf{51.0}$_{\scriptscriptstyle\pm0.7}$ & \textbf{39.1}$_{\scriptscriptstyle\pm0.6}$ & \textbf{63.6}$_{\scriptscriptstyle\pm0.4}$ & \textbf{50.3}$_{\scriptscriptstyle\pm0.4}$ \\
\midrule
\multicolumn{15}{l}{\textit{InternVL3.5-2B student}} \\
\color{gray}InternVL3.5-2B (base) & \color{gray}33.9$_{\scriptscriptstyle\pm1.0}$ & \color{gray}51.9$_{\scriptscriptstyle\pm0.9}$ & \color{gray}30.3$_{\scriptscriptstyle\pm2.0}$ & \color{gray}26.9$_{\scriptscriptstyle\pm1.3}$ & \color{gray}45.2$_{\scriptscriptstyle\pm1.8}$ & \color{gray}26.9$_{\scriptscriptstyle\pm0.9}$ & \color{gray}57.1$_{\scriptscriptstyle\pm1.2}$ & \color{gray}75.6$_{\scriptscriptstyle\pm0.9}$ & \color{gray}51.4$_{\scriptscriptstyle\pm1.1}$ & \color{gray}18.4$_{\scriptscriptstyle\pm0.3}$ & \color{gray}38.5$_{\scriptscriptstyle\pm0.6}$ & \color{gray}35.9$_{\scriptscriptstyle\pm0.6}$ & \color{gray}65.4$_{\scriptscriptstyle\pm0.4}$ & \color{gray}49.3$_{\scriptscriptstyle\pm0.4}$ \\
\color{gray}Vanilla OPD & \color{gray}17.9$_{\scriptscriptstyle\pm0.9}$ & \color{gray}21.7$_{\scriptscriptstyle\pm0.9}$ & \color{gray}24.3$_{\scriptscriptstyle\pm1.9}$ & \color{gray}29.2$_{\scriptscriptstyle\pm1.2}$ & \color{gray}27.5$_{\scriptscriptstyle\pm1.9}$ & \color{gray}15.7$_{\scriptscriptstyle\pm0.8}$ & \color{gray}32.5$_{\scriptscriptstyle\pm1.1}$ & \color{gray}31.4$_{\scriptscriptstyle\pm1.0}$ & \color{gray}41.0$_{\scriptscriptstyle\pm0.9}$ & \color{gray}34.2$_{\scriptscriptstyle\pm6.4}$ & \color{gray}1.4$_{\scriptscriptstyle\pm1.0}$ & \color{gray}22.7$_{\scriptscriptstyle\pm0.6}$ & \color{gray}53.8$_{\scriptscriptstyle\pm1.3}$ & \color{gray}36.9$_{\scriptscriptstyle\pm0.7}$ \\
\cmidrule(lr){1-15}
OPD w/ caption & 35.8$_{\scriptscriptstyle\pm1.0}$ & 48.3$_{\scriptscriptstyle\pm1.0}$ & 35.3$_{\scriptscriptstyle\pm2.1}$ & 29.2$_{\scriptscriptstyle\pm1.2}$ & 45.5$_{\scriptscriptstyle\pm1.9}$ & 26.0$_{\scriptscriptstyle\pm0.8}$ & 59.0$_{\scriptscriptstyle\pm1.2}$ & 70.5$_{\scriptscriptstyle\pm1.0}$ & 52.4$_{\scriptscriptstyle\pm0.9}$ & 25.7$_{\scriptscriptstyle\pm0.1}$ & 53.2$_{\scriptscriptstyle\pm0.2}$ & 36.7$_{\scriptscriptstyle\pm0.6}$ & 60.6$_{\scriptscriptstyle\pm0.4}$ & 47.6$_{\scriptscriptstyle\pm0.4}$ \\
LEGO-OPD~\cite{shin2026lego} & 35.9$_{\scriptscriptstyle\pm1.0}$ & 51.4$_{\scriptscriptstyle\pm1.0}$ & 36.8$_{\scriptscriptstyle\pm2.2}$ & \textbf{31.0}$_{\scriptscriptstyle\pm1.3}$ & 48.4$_{\scriptscriptstyle\pm1.9}$ & 26.1$_{\scriptscriptstyle\pm0.9}$ & 60.5$_{\scriptscriptstyle\pm1.2}$ & \textbf{75.8}$_{\scriptscriptstyle\pm1.0}$ & 50.8$_{\scriptscriptstyle\pm1.1}$ & 20.8$_{\scriptscriptstyle\pm0.2}$ & 44.0$_{\scriptscriptstyle\pm0.6}$ & 38.3$_{\scriptscriptstyle\pm0.6}$ & 64.5$_{\scriptscriptstyle\pm0.4}$ & 50.2$_{\scriptscriptstyle\pm0.4}$ \\
\rowcolor{ourscolor}\oursicon\ours{} & \textbf{38.7}$_{\scriptscriptstyle\pm1.1}$ & \textbf{59.9}$_{\scriptscriptstyle\pm1.0}$ & \textbf{42.3}$_{\scriptscriptstyle\pm2.2}$ & 30.7$_{\scriptscriptstyle\pm1.3}$ & \textbf{49.8}$_{\scriptscriptstyle\pm1.9}$ & \textbf{26.2}$_{\scriptscriptstyle\pm0.9}$ & \textbf{62.2}$_{\scriptscriptstyle\pm1.1}$ & 74.9$_{\scriptscriptstyle\pm1.0}$ & \textbf{54.2}$_{\scriptscriptstyle\pm0.9}$ & \textbf{19.5}$_{\scriptscriptstyle\pm0.2}$ & \textbf{40.7}$_{\scriptscriptstyle\pm0.5}$ & \textbf{41.2}$_{\scriptscriptstyle\pm0.6}$ & \textbf{66.2}$_{\scriptscriptstyle\pm0.4}$ & \textbf{52.6}$_{\scriptscriptstyle\pm0.4}$ \\
\bottomrule
\end{tabular}}
\end{table*}

\subsection{Dual-teacher results}
\begin{figure}[t]
\centering
\includegraphics[width=\linewidth]{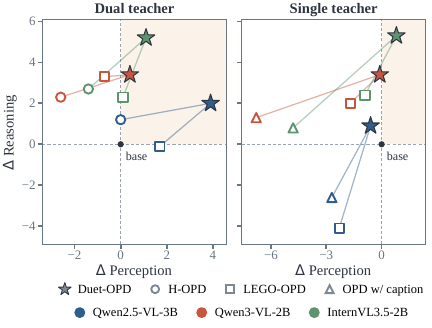}
\caption{Change of the reasoning and the perception average over the base student (\cref{tab:dual,tab:single}). Colors denote students and markers denote methods; lines link each baseline to \ours{} on the same student, and the base student is at the origin. In both settings and for every student, \ours{} lies to the upper right of all baselines, i.e., it is better in both reasoning and perception. Vanilla OPD lies outside the plot (about $-13$ in reasoning and $-12$ in perception).}
\label{fig:tradeoff}
\end{figure}
\cref{tab:dual} and \cref{fig:tradeoff} (left) report the results with both teachers.
\ours{} has the best overall average on all three students (46.7, 50.5, and 52.6), 2.1, 0.6, and 2.0 points above the strongest baseline, LEGO-OPD.

\paragraph{Stronger reasoning.}
\ours{} has the best reasoning average on all three students (32.9, 39.1, and 41.1), 2.0, 3.4, and 5.2 points above the base student.
Averaged over the three students, it gains 3.5 points, compared with 2.1 points for H-OPD and 1.8 points for LEGO-OPD.
On Qwen3-VL, \ours{} is on par in reasoning with the concurrent work LEGO-OPD (39.1 vs.\ 39.0).

\paragraph{Stronger perception.}
\ours{} also has the best perception average on all three students (63.3, 64.1, and 66.5, compared with 59.4, 61.1, and 64.0 for H-OPD and 61.1, 63.0, and 65.5 for LEGO-OPD).
Averaged over the three students, it gains 1.8 points over the base student, while H-OPD loses 1.3 points and LEGO-OPD gains 0.4 points.
This includes fewer hallucinations: \ours{} has the lowest CHAIR-i and CHAIR-s among the distilled students (CHAIR-s 40.4, 47.9, and 39.1, compared with 51.3, 54.6, and 44.1 for H-OPD and 46.3, 52.5, and 43.6 for LEGO-OPD).
A possible reason is the scope of the text-only teacher: H-OPD and LEGO-OPD let it supervise every token, including the tokens that depend on the image, while \ours{} uses it only on the reasoning tokens and leaves the visual tokens to the VLM teacher.

\begin{table}[t]
\centering
\caption{Comparison with VL-OPD and VA-OPD, dual-teacher setting on Qwen3-VL-2B (same protocol as \cref{tab:dual}). Both learn every token from the VLM teacher; VA-OPD also uses the token weighting of \ours{} ($\lambda=0.5$, $\rho=0.2$). \ours{} improves the reasoning over both.}
\label{tab:abl_teacher}
\small
\renewcommand{\arraystretch}{1.2}
\setlength{\tabcolsep}{3pt}
\begin{tabular}{@{}>{\raggedright\arraybackslash}p{3.6cm}*{3}{>{\centering\arraybackslash}p{0.7cm}}@{}}
\toprule
Setting & Reas. & Perc. & All \\
\midrule
\textcolor{gray}{Qwen3-VL-2B (base)} & \textcolor{gray}{35.7} & \textcolor{gray}{63.7} & \textcolor{gray}{48.4} \\
\midrule
VL-OPD & 36.1 & 64.1 & 48.8 \\
VA-OPD & 37.0 & 63.8 & 49.2 \\
\rowcolor{ourscolor}\oursicon\ours{} (Ours) & \textbf{39.1} & \textbf{64.1} & \textbf{50.5} \\
\bottomrule
\end{tabular}
\vspace{8pt}
\caption{Different image degradation methods for finding visual tokens, dual-teacher setting on Qwen3-VL-2B (same protocol as \cref{tab:dual}). The image dependence of each token is the JSD between the student's predictions with the image and with a degraded image: removed from the input (Ours) or downsampled to 10\% of its resolution. The two methods give similar results.}
\label{tab:abl_score}
\small
\renewcommand{\arraystretch}{1.2}
\setlength{\tabcolsep}{3pt}
\begin{tabular}{@{}>{\raggedright\arraybackslash}p{3.6cm}*{3}{>{\centering\arraybackslash}p{0.7cm}}@{}}
\toprule
Setting & Reas. & Perc. & All \\
\midrule
\textcolor{gray}{Qwen3-VL-2B (base)} & \textcolor{gray}{35.7} & \textcolor{gray}{63.7} & \textcolor{gray}{48.4} \\
\midrule
Downsample image & 38.4 & 63.9 & 50.0 \\
\rowcolor{ourscolor}\oursicon Remove image (Ours) & \textbf{39.1} & \textbf{64.1} & \textbf{50.5} \\
\bottomrule
\end{tabular}
\end{table}

\subsection{Single-teacher results}
In the single-teacher setting, the only teacher is the text-only LLM teacher. We show the results in \cref{tab:single} and \cref{fig:tradeoff} (right).
The key question is whether the student can learn reasoning from this teacher without losing its perception.

\paragraph{Learning every token from the LLM teacher collapses the student.}
Vanilla OPD lowers both the reasoning and the perception average, by 12.7, 13.8, and 13.2 points and by 10.2, 15.0, and 11.6 points, so its overall average falls by 11.5, 14.3, and 12.4 points.
CV-Bench falls to 22.8, 21.6, and 31.4, far below the base student (66.9, 79.0, and 75.6).
One thing to point out is that its low CHAIR values do not mean fewer hallucinations: its descriptions become short and name few objects.

\paragraph{A caption does not replace the image.}
OPD w/ caption gives the LLM teacher an image description written by the initial student.
This avoids the collapse, but the perception average still falls 2.7, 6.8, and 4.8 points below the base student, and CHAIR-s rises to 56.5, 62.2, and 53.2.
LEGO-OPD with self residual keeps more of the perception (1.6 points below the base student on average), but it gains little reasoning (0.1 points on average) and loses 4.1 points of reasoning on Qwen2.5-VL.
A caption is a fixed and lossy summary of the image, and it can miss the spatial and attribute details that a response needs.

\paragraph{\ours{} is better in both reasoning and perception.}
\ours{} has the best reasoning average on all three students (31.8, 39.1, and 41.2), 3.5, 1.4, and 2.9 points above the strongest baseline, and 0.9, 3.4, and 5.3 points above the base student.
It also has the best perception average (58.8, 63.6, and 66.2), 1.7, 1.6, and 1.7 points above the strongest baseline and within 1.0 point of the base student, with the lowest CHAIR among the methods that keep their perception.
Its overall average is therefore the best on all three students (44.1, 50.3, and 52.6), 2.9, 1.5, and 2.4 points above the strongest baseline, although it reads no image description.
As in the dual-teacher setting, the text-only teacher supervises only the reasoning tokens, and the visual tokens are kept by the anchor to the initial student (\cref{tab:abl_anchor}).
On Qwen2.5-VL, however, \ours{} only matches the base student overall (44.1 vs.\ 43.8).

\subsection{Training cost}
\ours{} and LEGO-OPD both run one extra forward pass per response, but LEGO-OPD builds a new teacher distribution at every token from three full-vocabulary distributions, including several top-$p$ selections, while \ours{} uses one existing teacher distribution per token.
On Qwen3-VL with one H200 GPU, a training step takes 101\,s for \ours{} and 134\,s for LEGO-OPD.

\section{Ablation studies}
\label{sec:ablation}
We ablate the key components of \ours{}: the LLM teacher on the reasoning tokens, the degraded image used to find the visual tokens, the selection of the visual tokens by image dependence, and the anchor on the visual tokens.
Each ablation changes one component and keeps everything else fixed.

\subsection{Does the text-only LLM teacher help?}
This ablation tests whether introducing the text-only LLM teacher helps.
We compare \ours{} with VL-OPD, where the VLM teacher supervises every token, in the dual-teacher setting on Qwen3-VL-2B.
VL-OPD has a reasoning average of 36.1, 3.0 points below \ours{} (39.1), and the same perception average (64.1; \cref{tab:abl_teacher}).
Since \ours{} gives half of the loss to the 20\% of tokens that are visual, a visual token weighs four times as much as a reasoning token.
VA-OPD~\cite{liu2026vaopd} uses this weighting but learns every token from the VLM teacher, and its reasoning average (37.0) is still 2.1 points below \ours{}.
The gain thus comes from the LLM teacher on the reasoning tokens, not from the reweighting.

\subsection{Image degradation for finding visual tokens}
This ablation tests whether the token split depends on one particular way of degrading the image.
In the dual-teacher setting on Qwen3-VL-2B, we compare the default, which removes the image from the input, with downsampling the image to 10\% of its resolution; both are evaluated with the protocol of \cref{tab:dual} and the same decoding.
The two degradations give similar results (\cref{tab:abl_score}): the overall average is 50.5 with the image removed and 50.0 with the downsampled image, the reasoning average is 39.1 and 38.4, and the perception average is 64.1 and 63.9.
The difference between these two ways of computing the image dependence therefore has little effect on the final results.

\subsection{Selecting the visual tokens by image dependence}
This ablation tests whether the visual tokens must be selected by image dependence, against two simpler alternatives in the single-teacher setting on Qwen3-VL-2B; everything else is unchanged.
The first alternative, a random 20\% of the tokens of each response, tests whether anchoring any 20\% of the tokens is enough.
The second, the first 20\% of the tokens of each response, is a natural selection by position: the image-dependent tokens concentrate near the beginning of the response (\cref{fig:pilot}b), where the student often describes the image.
The ablations are evaluated with the protocol of \cref{tab:single}.
Random selection loses most of the gain (\cref{tab:abl_select}): the overall average falls from 50.3 to 42.6, the reasoning average from 39.1 to 29.8, and the perception average from 63.6 to 58.0.
Most of the image-dependent tokens are then supervised by the LLM teacher, which cannot see the image, and the student partly loses its use of the image.
Selecting the first 20\% of the tokens keeps the perception (62.8 vs.\ 63.6) but lowers the reasoning average by 2.6 points (36.5 vs.\ 39.1), since the image-dependent tokens later in the reasoning are still learned from the LLM teacher.
Selecting the visual tokens by image dependence is therefore essential.

\begin{table}[t]
\centering
\caption{Selecting the visual tokens, single-teacher setting on Qwen3-VL-2B. All three anchor 20\% of the tokens of each response. Random selection of 20\% of the tokens loses most of the gain of selecting them by image dependence, and selecting the first 20\% keeps the perception but loses reasoning.}
\label{tab:abl_select}
\small
\renewcommand{\arraystretch}{1.2}
\setlength{\tabcolsep}{3pt}
\begin{tabular}{@{}>{\raggedright\arraybackslash}p{3.6cm}*{3}{>{\centering\arraybackslash}p{0.7cm}}@{}}
\toprule
Setting & Reas. & Perc. & All \\
\midrule
\textcolor{gray}{Qwen3-VL-2B (base)} & \textcolor{gray}{35.7} & \textcolor{gray}{63.7} & \textcolor{gray}{48.4} \\
\midrule
Random 20\% & 29.8 & 58.0 & 42.6 \\
First 20\% (by position) & 36.5 & 62.8 & 48.5 \\
\rowcolor{ourscolor}\oursicon Image dependence (Ours) & \textbf{39.1} & \textbf{63.6} & \textbf{50.3} \\
\bottomrule
\end{tabular}
\end{table}

\subsection{Anchor on the visual tokens}
This ablation tests whether the visual tokens need supervision when no VLM teacher is available.
We remove the anchor to the frozen initial student, so the visual tokens receive no loss and only the reasoning tokens are distilled from the LLM teacher.
Without the anchor, the student collapses: the overall average falls from 50.3 to 36.6, and the reasoning average from 39.1 to 21.7 (\cref{tab:abl_anchor}).
This is the same failure as Vanilla OPD, which supervises every token with the LLM teacher: both reach a reasoning average of only about 22 (21.7 and 21.9, \cref{tab:abl_anchor}).
Neither learning the visual tokens from the text-only teacher nor leaving them unsupervised keeps the student's use of the image.
With the anchor, the student stays close to the perception of the base student (63.6 vs.\ 63.7) and improves its reasoning (39.1 vs.\ 35.7).

\section{Limitations}
\begin{table}[t]
\centering
\caption{Different supervision of the visual tokens, single-teacher setting on Qwen3-VL-2B. Learning them from the text-only teacher (Vanilla OPD) or leaving them unsupervised (No anchor) degrades the student; anchoring them to the initial student keeps its perception and improves its reasoning.}
\label{tab:abl_anchor}
\small
\renewcommand{\arraystretch}{1.2}
\setlength{\tabcolsep}{3pt}
\begin{tabular}{@{}>{\raggedright\arraybackslash}p{3.6cm}*{3}{>{\centering\arraybackslash}p{0.7cm}}@{}}
\toprule
Setting & Reas. & Perc. & All \\
\midrule
\textcolor{gray}{Qwen3-VL-2B (base)} & \textcolor{gray}{35.7} & \textcolor{gray}{63.7} & \textcolor{gray}{48.4} \\
\midrule
Vanilla OPD & 21.9 & 48.7 & 34.1 \\
No anchor & 21.7 & 54.5 & 36.6 \\
\rowcolor{ourscolor}\oursicon Anchor (Ours) & \textbf{39.1} & \textbf{63.6} & \textbf{50.3} \\
\bottomrule
\end{tabular}
\end{table}

\label{sec:limitations}
All students in this study have 2--3B parameters and all teachers have 4--7B parameters; we have not tested larger models.
\ours{} compares the teacher and student distributions token by token, so both teachers must use the same tokenizer as the student; all models here use the Qwen tokenizer, and teachers with other tokenizers would need a token mapping.
This requirement is not specific to \ours{}: H-OPD and LEGO-OPD also combine the two teachers token by token and need the same tokenizer.
The token split uses a fixed ratio $\rho=0.2$ for every response, although the share of image-dependent tokens differs across questions.
Future work could select the top 20\% of tokens over a batch instead of within each response, or use a threshold on the image dependence instead of a fixed ratio.

\section{Conclusion}
\label{sec:conclusion}
This paper studied how a text-only LLM, which reasons well but cannot see the image, can teach a VLM student through on-policy distillation on multimodal data.
We observed that the dependence on the image is concentrated on a small share of the tokens in a response, and that the LLM teacher is unreliable on these tokens.
Based on this observation, we proposed \ours{}, which splits each response by the student's own image dependence, supervises the visual tokens with a model that sees the image, and supervises the reasoning tokens with the LLM teacher.
With a VLM teacher on the visual tokens, \ours{} has the best overall average on all three student--teacher pairs, with generally stronger reasoning, higher perception, and less hallucination than H-OPD and LEGO-OPD.
\ours{} also works when the only teacher is a text-only LLM, with no VLM teacher and no image description: anchoring the visual tokens to the frozen initial student prevents the collapse of standard OPD, so the student learns to reason from the LLM teacher while it keeps its perception, with a higher overall average than OPD with an image caption and LEGO-OPD.
The same split may apply beyond images: for video, audio, or other modalities, the tokens that depend on the extra input can learn from a teacher that perceives it, while the rest learn from a stronger text-only teacher.

\section*{LLM Usage Statement}
We used an LLM-based assistant (Claude, Anthropic) for coding assistance, literature review, and polishing the writing of this paper. We also used ChatGPT (OpenAI) as a simulated reviewer to check the paper for grammar errors and weaknesses in the writing before submission. The authors checked all writing, code, and results and take full responsibility for the content of the paper.

\section*{Acknowledgments}
The research reported in this publication was supported by funding from King Abdullah University of Science and Technology (KAUST) - Center of Excellence for Generative AI, under award number 5940.

{
    \small
    \bibliographystyle{ieeenat_fullname}
    \bibliography{main}
}

\clearpage
\makeatletter
\setlength{\@dblfptop}{0pt}
\setlength{\@dblfpsep}{22pt plus 6pt}
\setlength{\@dblfpbot}{0pt plus 1fil}
\newcommand{\figcaptype}{\def\@captype{figure}}
\makeatother
\renewcommand{\dbltopfraction}{1.0}
\setcounter{dbltopnumber}{4}
\renewcommand{\topfraction}{0.9}
\renewcommand{\textfraction}{0.05}
\renewcommand{\dblfloatpagefraction}{0.8}

\maketitlesupplementary
\appendix
\setcounter{figure}{0}
\setcounter{table}{0}
\renewcommand{\theHfigure}{supp.\arabic{figure}}
\renewcommand{\theHtable}{supp.\arabic{table}}

\section{Evaluation details}
\label{sec:app_eval}
Each benchmark uses its standard evaluation split (VisPz 1,168 items, WeMath 1,740, MVision 304 (the official testmini split), RBench-M 665, LogicV 447, VisuL 1,000, MMStar 1,500, CV-Bench 1,438, BLINK 1,901). For CV-Bench we use only its two 2D tasks (counting and spatial relation).
All answers are graded by rules; no model is used as a judge.
InternVL3.5 is evaluated in two modes: the default mode uses its chat template with no system prompt, like the other models, and the model decides whether to think; the thinking mode uses its official thinking system prompt with temperature 0.6, and BLINK then uses the sampling protocol, because a short direct answer would cut the thinking. For InternVL3.5, each accuracy cell reports the better of the two modes.

\paragraph{Answer forcing.}
The prompts ask for the final answer in \texttt{\textbackslash boxed\{\}} (MMStar: the option letter), which a rule-based extractor reads.
If a response reaches the 16K-token limit or ends without an extractable answer, we append the cue ``Therefore, the final answer is \texttt{\$\textbackslash boxed\{}'' to it and let the model continue for up to 32 greedy tokens; the result is graded by the same rules and counts as wrong if it still has no answer.
Other responses are not changed, and all methods are evaluated this way.

\paragraph{Errors.}
For an accuracy cell, let $c_i$ be the fraction of correct samples for item $i$ of a benchmark with $N$ items (on BLINK, the single greedy answer is either correct or not).
The cell reports the mean $\bar c=\frac{1}{N}\sum_i c_i$ and its standard error $\sqrt{\sum_i (c_i-\bar c)^2/\big(N(N-1)\big)}$ over the items.
A CHAIR cell reports the mean and the sample standard deviation over the four runs, where run $j$ consists of the $j$-th description of every image.
For the averages (Reas., Perc., and All) we treat the columns as independent: an average of $K$ columns with errors $e_1,\dots,e_K$ has error $\sqrt{\sum_k e_k^2}/K$.
For InternVL3.5, each cell keeps the error of the mode whose result it reports.

\section{Implementation details}
\label{sec:app_impl}

\paragraph{Models.}
\cref{tab:app_models} lists the models of each family.
The LLM teacher is the same for all three families.
In the single-teacher setting the VLM teacher is not used, and the frozen initial student $\pi_0$ takes its place on the visual tokens.

\begin{table}[t]
\centering
\small
\setlength{\tabcolsep}{10pt}
\begin{tabular}{@{}ll@{}}
\toprule
Student & VLM teacher \\
\midrule
Qwen2.5-VL-3B-Instruct & Qwen2.5-VL-7B-Instruct \\
Qwen3-VL-2B-Instruct & Qwen3-VL-4B-Instruct \\
InternVL3.5-2B & InternVL3.5-4B \\
\bottomrule
\end{tabular}
\vspace{5pt}
\caption{Students and VLM teachers of the three model families. The LLM teacher is Qwen3-4B-Instruct-2507 for all of them. All models are the instruction-tuned releases.}
\label{tab:app_models}
\end{table}

\paragraph{Hyperparameters.}
\cref{tab:app_hparams} lists the training and evaluation settings.

\begin{table}[t]
\centering
\footnotesize
\setlength{\tabcolsep}{6pt}
\renewcommand{\arraystretch}{1.0}
\begin{tabular}{@{}lll@{}}
\toprule
 & Hyperparameter & Value \\
\midrule
\multirow{8}{*}{Training} & Training questions & 8,000 \\
 & Training steps & 300 \\
 & Questions per step & 16 \\
 & Optimizer & AdamW \\
 & Learning rate & $3\times10^{-6}$ \\
 & Weight decay & 0 \\
 & Learning-rate schedule & cosine, 10 warm-up steps \\
 & Precision & bfloat16 \\
\midrule
\multirow{4}{*}{Rollout} & Responses per question & 4 \\
 & Temperature & 1.0 \\
 & Top-$p$ & 1.0 \\
 & Max.\ response length & 4,096 \\
\midrule
\multirow{3}{*}{Loss} & Divergence $D_t$ & reverse KL \\
 & Loss weight $\lambda$ & 0.5 \\
 & Visual-token fraction $\rho$ & 0.2 \\
\midrule
\multirow{6}{*}{Evaluation} & Samples per item & 4 \\
 & Temperature & 0.7 \\
 & Top-$p$ / top-$k$ & 0.8 / 20 \\
 & Presence penalty & 1.5 \\
 & Max.\ response length & 16,384 \\
 & Answer-forcing length & 32 \\
\bottomrule
\end{tabular}
\vspace{5pt}
\caption{Hyperparameters, shared by all methods and all three model families.}
\label{tab:app_hparams}
\end{table}

\paragraph{Training data.}
A run of 300 steps with 16 questions per step uses 4,800 of the 8,000 questions, each once, in the same order for every method.
Each question has one image.
The student and the VLM teacher read the image and the question.
The LLM teacher reads only the question, in its own chat template.

\paragraph{Rollouts and loss.}
The current student samples the responses with vLLM, and the teachers score them by teacher forcing, so every method is trained on the student's own responses.
$D_t(\pi)$ in Eqs.~(3) and (4) of the main paper is the reverse KL divergence $\mathrm{KL}\big(\pi_\theta(\cdot\mid y_{<t})\,\|\,\pi(\cdot\mid y_{<t})\big)$ over the full vocabulary at position $t$, where each model receives its own input (image and question, or only the question).
Since each part is averaged over its own tokens, the two parts have equal weight in every response.

\paragraph{Image dependence.}
For each response, we run $\pi_{\mathrm{s}}$ once with the image and once without it.
For the run without the image we keep the same chat template and drop the image placeholder, so the student sees only the question and the response.
The image dependence $s_t$ is the JSD between the two next-token distributions at each position of the response.
In each response, the fraction $\rho$ of tokens with the highest $s_t$ are the visual tokens.
The scores are computed without gradient.
In the downsampling variant of Tab.~5 of the main paper, the image is shrunk to 10\% of its width and height with bilinear filtering and enlarged back with nearest-neighbor filtering, so the number of visual tokens of the image stays the same.

\paragraph{Algorithm.}
\cref{alg:duet} summarizes one training step.
The two settings differ only in the image teacher $\pi_{\mathrm{I}}$ and the model $\pi_{\mathrm{s}}$ that measures the image dependence.

\begin{algorithm}[t]
\caption{One training step of \ours{}.}
\label{alg:duet}
\small
\begin{algorithmic}[1]
\Require student $\pi_\theta$, LLM teacher $\pi_{\mathrm{LLM}}$, image teacher $\pi_{\mathrm{I}}$, scoring model $\pi_{\mathrm{s}}$, $\rho=0.2$, $\lambda=0.5$
\Statex \textit{Dual:} $\pi_{\mathrm{I}}=\pi_{\mathrm{VLM}}$, $\pi_{\mathrm{s}}=\pi_\theta$.\quad \textit{Single:} $\pi_{\mathrm{I}}=\pi_{\mathrm{s}}=\pi_0$.
\State Sample a batch $\mathcal{B}$ of responses $y\sim\pi_\theta(\cdot\mid I,q)$
\For{each response $y\in\mathcal{B}$}
  \State Run $\pi_{\mathrm{s}}$ on $(I,q,y)$ and on $(\tilde I,q,y)$, without gradient
  \State $s_t\gets$ JSD of the two next-token distributions at position $t$
  \State $\mathcal{V}\gets$ the top-$\rho$ fraction of positions by $s_t$;\; $\mathcal{R}\gets$ the rest
  \State Score $y$ with $\pi_{\mathrm{I}}$ on $(I,q,y)$ and with $\pi_{\mathrm{LLM}}$ on $(q,y)$
  \State $\mathcal{L}_y\gets\frac{\lambda}{|\mathcal{V}|}\sum_{t\in\mathcal{V}}D_t(\pi_{\mathrm{I}})+\frac{1-\lambda}{|\mathcal{R}|}\sum_{t\in\mathcal{R}}D_t(\pi_{\mathrm{LLM}})$
\EndFor
\State Update $\theta$ with AdamW on $\frac{1}{|\mathcal{B}|}\sum_{y\in\mathcal{B}}\mathcal{L}_y$
\end{algorithmic}
\end{algorithm}

\section{Reproduction of H-OPD and LEGO-OPD}
\label{sec:app_repro}
\begin{table*}[t]
\centering
\footnotesize
\setlength{\tabcolsep}{5pt}
\renewcommand{\arraystretch}{1.25}
\begin{tabular}{l|cccccc|cc}
\toprule
Method & MathVerse & MATH-Vision & MathVista & MMMU-Pro & RBench-M & Olymp-MM & Avg. & $\Delta$ \\
\midrule
\multicolumn{9}{l}{\textit{Qwen3-VL-2B-Instruct (base)}} \\
\quad\color{gray}Reported & \color{gray}51.5 & \color{gray}28.0 & \color{gray}66.6 & \color{gray}37.4 & \color{gray}19.6 & \color{gray}37.6 & \color{gray}40.1 & \\
\quad Our reproduction & 52.6 & 25.7 & 67.6 & 37.1 & 20.9 & 39.3 & \textbf{40.5} & \textcolor{green!45!black}{$+0.4$} \\
\midrule
\multicolumn{9}{l}{\textit{H-OPD}} \\
\quad\color{gray}Reported & \color{gray}55.4 & \color{gray}32.4 & \color{gray}67.7 & \color{gray}39.4 & \color{gray}26.9 & \color{gray}39.1 & \color{gray}43.5 & \\
\quad Our reproduction & 58.4 & 34.3 & 68.6 & 41.3 & 26.6 & 43.5 & \textbf{45.5} & \textcolor{green!45!black}{$+2.0$} \\
\midrule
\multicolumn{9}{l}{\textit{LEGO-OPD}} \\
\quad\color{gray}Reported & \color{gray}57.0 & \color{gray}33.4 & \color{gray}69.6 & \color{gray}41.0 & \color{gray}29.2 & \color{gray}44.9 & \color{gray}45.8 & \\
\quad Our reproduction & 58.8 & 34.5 & 71.4 & 41.5 & 28.5 & 43.9 & \textbf{46.4} & \textcolor{green!45!black}{$+0.6$} \\
\bottomrule
\end{tabular}
\vspace{5pt}
\caption{Our reproduction of H-OPD and LEGO-OPD in the setting of LEGO-OPD (Qwen3-VL-2B-Instruct student), with the same training recipe and evaluation as that paper. \emph{Reported}: Table~1 of the LEGO-OPD paper ($\rho=1$). Accuracy (\%), mean of five samples per item; $\Delta$: our average minus the reported one.}
\label{tab:app_repro}
\end{table*}

Neither H-OPD nor LEGO-OPD has released its code, so we implement both baselines ourselves from their papers.
To check our implementations, we train them in the setting of LEGO-OPD and compare with the numbers reported there.
We follow its recipe: a Qwen3-VL-2B-Instruct student, Qwen3-VL-4B-Instruct as the VLM teacher, Qwen3-4B-Instruct-2507 as the LLM teacher, the 55K MMFineReason questions, 200 steps with 128 responses per step, learning rate $10^{-6}$, responses of up to 12,384 tokens, and the top-16 OPD loss with $\rho=1$ for LEGO-OPD.
We also follow its evaluation: five samples per item with temperature 0.9, top-$p$ 0.95, top-$k$ 100, min-$p$ 0.01, and repetition penalty 1.03, up to 12,384 tokens.
We grade all answers by rules, while LEGO-OPD maps the unresolved answers with an LLM.
\cref{tab:app_repro} shows the six multimodal reasoning benchmarks of that paper.
Our base student starts from nearly the same accuracy as the reported one (40.5 vs.\ 40.1), so the two evaluations agree.
Our H-OPD and LEGO-OPD both match or exceed the reported numbers on average (45.5 vs.\ 43.5 and 46.4 vs.\ 45.8), so our implementations of these baselines are faithful.

\section{Per-benchmark results of the ablations}
\label{sec:app_ablation}
\begin{table*}[t]
\centering
\footnotesize
\setlength{\tabcolsep}{3pt}
\renewcommand{\arraystretch}{1.2}
\resizebox{\textwidth}{!}{%
\begin{tabular}{l|cccccc|ccccc|ccc}
\toprule
 & \multicolumn{6}{c|}{Visual reasoning} & \multicolumn{5}{c|}{Visual perception} & \multicolumn{3}{c}{Avg.} \\
\cmidrule(lr){2-7}\cmidrule(lr){8-12}\cmidrule(lr){13-15}
Setting & VisPz & WeMath & MVision & RBench-M & LogicV & VisuL & MMStar & CV-Bench & BLINK & CHAIR$_i\downarrow$ & CHAIR$_s\downarrow$ & Reas. & Perc. & All \\
\midrule
\color{gray}Qwen3-VL-2B-Instruct (base) & \color{gray}33.3 & \color{gray}56.6 & \color{gray}28.5 & \color{gray}26.1 & \color{gray}46.3 & \color{gray}23.6 & \color{gray}58.2 & \color{gray}79.0 & \color{gray}52.7 & \color{gray}22.9 & \color{gray}48.5 & \color{gray}35.7 & \color{gray}63.7 & \color{gray}48.4 \\
\midrule
\multicolumn{15}{l}{\textit{Table~4 of the main paper: teacher of the reasoning tokens (dual-teacher setting)}} \\
VL-OPD & 30.1 & 57.2 & 28.5 & 27.2 & 48.5 & 25.1 & 60.6 & 77.8 & \textbf{52.7} & 22.6 & 48.2 & 36.1 & 64.1 & 48.8 \\
VA-OPD & 31.5 & 58.1 & 29.2 & \textbf{29.2} & 48.0 & 26.1 & 62.3 & 79.0 & 50.0 & 23.0 & 49.2 & 37.0 & 63.8 & 49.2 \\
\rowcolor{ourscolor}\oursicon \ours{} & \textbf{33.7} & \textbf{60.8} & \textbf{33.4} & 28.9 & \textbf{51.6} & \textbf{26.4} & \textbf{63.0} & \textbf{79.1} & 48.8 & \textbf{22.5} & \textbf{47.9} & \textbf{39.1} & \textbf{64.1} & \textbf{50.5} \\
\midrule
\multicolumn{15}{l}{\textit{Table~5 of the main paper: image degradation for the image dependence (dual-teacher setting)}} \\
Downsample image & \textbf{33.9} & \textbf{61.3} & 30.3 & 28.0 & 50.7 & 26.1 & 62.7 & 78.4 & \textbf{50.0} & 22.9 & 48.8 & 38.4 & 63.9 & 50.0 \\
\rowcolor{ourscolor}\oursicon Remove image (Ours) & 33.7 & 60.8 & \textbf{33.4} & \textbf{28.9} & \textbf{51.6} & \textbf{26.4} & \textbf{63.0} & \textbf{79.1} & 48.8 & \textbf{22.5} & \textbf{47.9} & \textbf{39.1} & \textbf{64.1} & \textbf{50.5} \\
\midrule
\multicolumn{15}{l}{\textit{Table~6 of the main paper: selection of the visual tokens (single-teacher setting)}} \\
Random 20\% & 27.2 & 37.4 & 26.6 & 26.1 & 36.6 & 24.8 & 46.8 & 56.3 & 44.6 & 36.0 & \textbf{21.9} & 29.8 & 58.0 & 42.6 \\
First 20\% (by position) & \textbf{34.6} & 54.6 & 30.9 & 26.5 & 47.1 & 25.4 & 57.6 & 78.1 & 50.3 & \textbf{24.0} & 47.9 & 36.5 & 62.8 & 48.5 \\
\rowcolor{ourscolor}\oursicon Image dependence (Ours) & 34.1 & \textbf{61.4} & \textbf{34.6} & \textbf{27.3} & \textbf{51.1} & \textbf{26.4} & \textbf{62.9} & \textbf{78.9} & \textbf{51.8} & 24.5 & 51.0 & \textbf{39.1} & \textbf{63.6} & \textbf{50.3} \\
\midrule
\multicolumn{15}{l}{\textit{Table~7 of the main paper: supervision of the visual tokens (single-teacher setting)}} \\
Vanilla OPD & 16.8 & 21.1 & 21.0 & 25.2 & 26.0 & 21.2 & 26.9 & 21.6 & 39.3 & 31.0 & 13.4 & 21.9 & 48.7 & 34.1 \\
No anchor & 17.5 & 21.6 & 19.8 & 25.3 & 28.0 & 18.0 & 30.0 & 25.0 & 40.1 & \textbf{19.8} & \textbf{3.1} & 21.7 & 54.5 & 36.6 \\
\rowcolor{ourscolor}\oursicon Anchor (Ours) & \textbf{34.1} & \textbf{61.4} & \textbf{34.6} & \textbf{27.3} & \textbf{51.1} & \textbf{26.4} & \textbf{62.9} & \textbf{78.9} & \textbf{51.8} & 24.5 & 51.0 & \textbf{39.1} & \textbf{63.6} & \textbf{50.3} \\
\bottomrule
\end{tabular}}
\vspace{5pt}
\caption{Per-benchmark results of the ablations of the main paper (Tables~4 to 7), all on the Qwen3-VL-2B-Instruct student, with the same evaluation setting as Table~2 of the main paper. Accuracy (\%); CHAIR: lower is better. Reas., Perc., and All are the averages shown in the main paper. Gray: the base student.}
\label{tab:supp_abl}
\end{table*}

\begin{figure}[t]
\centering
\includegraphics[width=\linewidth]{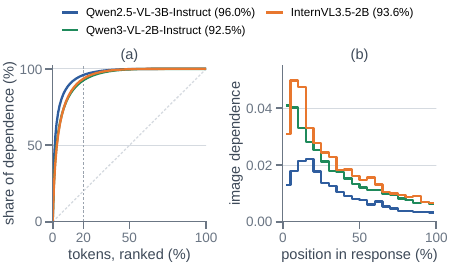}
\caption{Image dependence of the three base students, measured as in Fig.~1 of the main paper (the Qwen3-VL-2B-Instruct curves are those of Fig.~1). (a) Share of the total image dependence carried by the most image-dependent tokens; the legend gives the share of the top 20\%. (b) Mean image dependence by position in the response.}
\label{fig:app_pilot}
\end{figure}

The ablation tables of the main paper (Tables~4 to 7) report only the averages over the reasoning benchmarks, the perception benchmarks, and all benchmarks.
\cref{tab:supp_abl} gives the result on every benchmark for the same runs.

\section{Image dependence of the three students}
\label{sec:app_pilot}
Fig.~1 of the main paper measures the image dependence of the base Qwen3-VL-2B-Instruct student.
\cref{fig:app_pilot} shows it together with the base Qwen2.5-VL-3B-Instruct and InternVL3.5-2B students, measured with the same protocol: 200 MMFineReason validation questions, two sampled responses per question (temperature 1.0, at most 1,024 tokens), and per token the JSD between the student's next-token distributions with the original image and with a copy at 10\% resolution.
The image dependence is sparse for all three students: the 20\% most image-dependent tokens carry 96.0\% of the total for Qwen2.5-VL and 93.6\% for InternVL3.5, compared with 92.5\% for Qwen3-VL.
For all three the dependence is highest in the first quarter of the response and then decreases; for Qwen2.5-VL and InternVL3.5 its peak lies slightly after the first tokens (at 15--20\% and 5--15\% of the response).

\section{More examples of visual tokens}
\label{sec:app_examples}
\begin{figure*}[p]
\noindent
\begin{minipage}[c]{0.26\textwidth}\centering
\includegraphics[width=\linewidth,height=4.2cm,keepaspectratio]{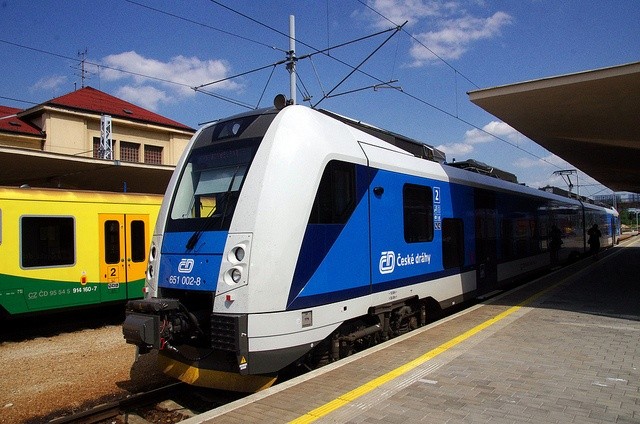}\\[3pt]
{\scriptsize\raggedright Where is the train from?\\[1pt]\begin{tabular}[t]{@{}l@{\hspace{1em}}l@{}}A. czech republic & B. america\\C. china & D. japan\end{tabular}\par}
\end{minipage}\hfill
\begin{minipage}[c]{0.72\textwidth}
{\fontsize{6.3pt}{8.2pt}\selectfont\ttfamily\raggedright\input{figures/supp_ex/ex_217}\par}
\end{minipage}
\caption{Visual tokens in a correct response of the base Qwen3-VL-2B-Instruct (greedy, 120 tokens). Highlighted: the top 20\% of tokens by the student's JSD between the input with and without the image. The selected tokens include the text on the train and its car number, both read from the image.}
\label{fig:app_ex217}
\end{figure*}

\begin{figure*}[p]
\noindent
\begin{minipage}[c]{0.26\textwidth}\centering
\includegraphics[width=\linewidth,height=4.2cm,keepaspectratio]{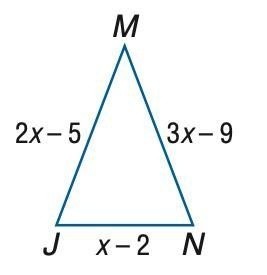}\\[3pt]
{\scriptsize\raggedright What is the length of side JM in triangle JMN?\par}
\end{minipage}\hfill
\begin{minipage}[c]{0.72\textwidth}
{\fontsize{6.3pt}{8.2pt}\selectfont\ttfamily\raggedright\input{figures/supp_ex/ex_261}\par}
\end{minipage}
\caption{Visual tokens in a correct response of the base Qwen3-VL-2B-Instruct (greedy, 245 tokens). Highlighted: the top 20\% of tokens by the student's JSD between the input with and without the image. The selected tokens include the side names and the expressions $2x-5$ and $3x-9$ read from the figure; the algebra that follows is left to the reasoning tokens.}
\label{fig:app_ex261}
\end{figure*}

\begin{figure*}[p]
\noindent
\begin{minipage}[c]{0.26\textwidth}\centering
\includegraphics[width=\linewidth,height=4.2cm,keepaspectratio]{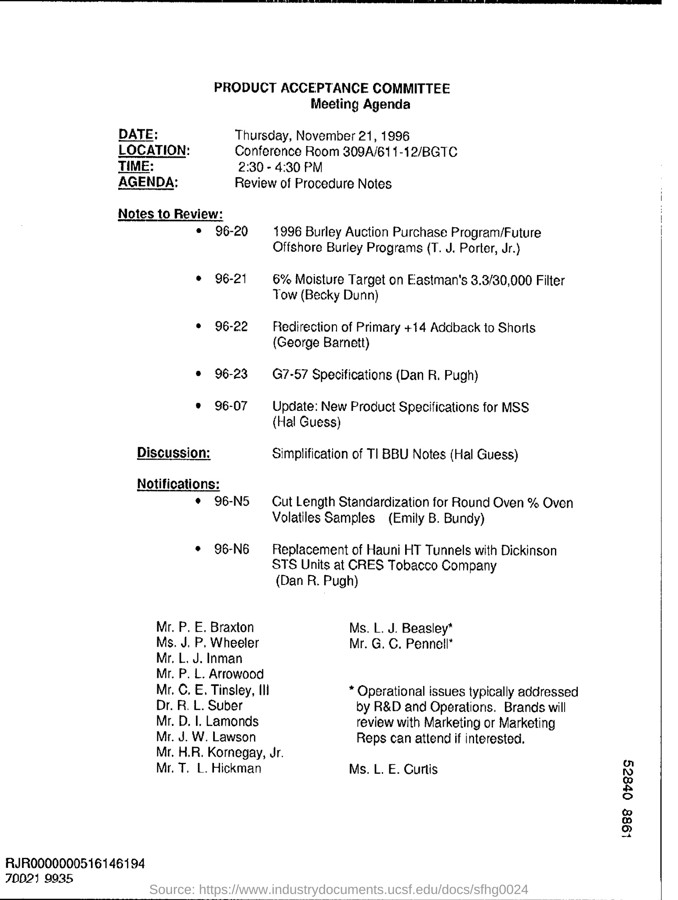}\\[3pt]
{\scriptsize\raggedright What is the date mentioned at the top of the document?\par}
\end{minipage}\hfill
\begin{minipage}[c]{0.72\textwidth}
{\fontsize{6.3pt}{8.2pt}\selectfont\ttfamily\raggedright\input{figures/supp_ex/ex_174}\par}
\end{minipage}
\caption{Visual tokens in a correct response of the base Qwen3-VL-2B-Instruct (greedy, 109 tokens). Highlighted: the top 20\% of tokens by the student's JSD between the input with and without the image. The selected tokens include the field name and the date read from the document; the date repeated in the final answer is mostly not selected.}
\label{fig:app_ex174}
\end{figure*}

\begin{figure*}[p]
\noindent
\begin{minipage}[c]{0.26\textwidth}\centering
\includegraphics[width=\linewidth,height=4.2cm,keepaspectratio]{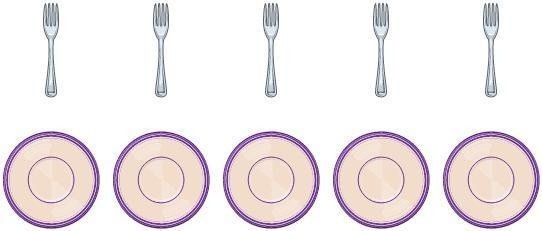}\\[3pt]
{\scriptsize\raggedright Are there enough forks for every plate?\par}
\end{minipage}\hfill
\begin{minipage}[c]{0.72\textwidth}
{\fontsize{6.3pt}{8.2pt}\selectfont\ttfamily\raggedright\input{figures/supp_ex/ex_150}\par}
\end{minipage}
\caption{Visual tokens in a correct response of the base Qwen3-VL-2B-Instruct (greedy, 132 tokens). Highlighted: the top 20\% of tokens by the student's JSD between the input with and without the image. The selected tokens include the rows of the image and the number of forks counted in it.}
\label{fig:app_ex150}
\end{figure*}

\begin{figure*}[p]
\noindent
\begin{minipage}[c]{0.26\textwidth}\centering
\includegraphics[width=\linewidth,height=4.2cm,keepaspectratio]{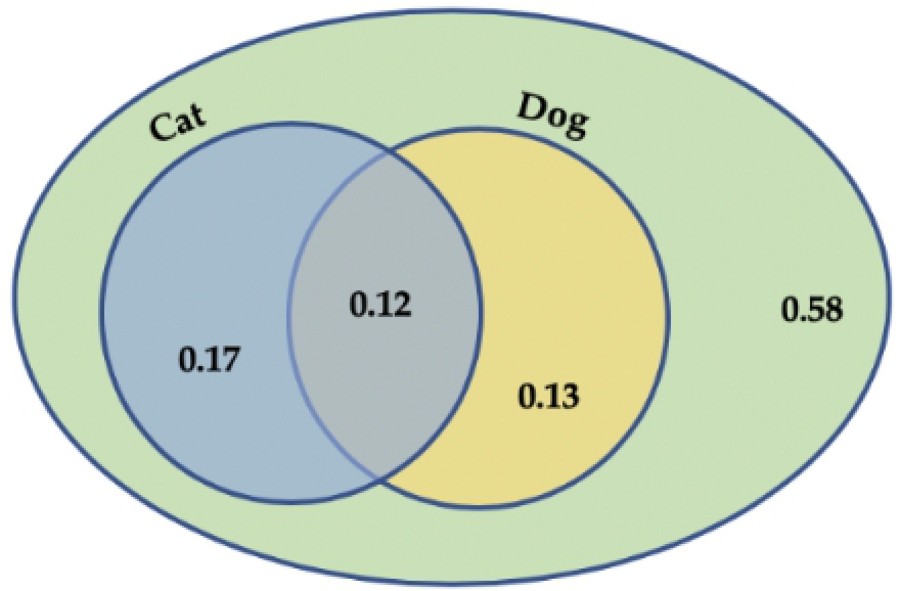}\\[3pt]
{\scriptsize\raggedright The Venn diagram shows cat and dog owners in a large sample of American pet owners. Find P(owns a dog given (s)he owns a cat).\par}
\end{minipage}\hfill
\begin{minipage}[c]{0.72\textwidth}
{\fontsize{6.3pt}{8.2pt}\selectfont\ttfamily\raggedright\input{figures/supp_ex/ex_191}\par}
\end{minipage}
\caption{Visual tokens in a correct response of the base Qwen3-VL-2B-Instruct (greedy, 423 tokens). Highlighted: the top 20\% of tokens by the student's JSD between the input with and without the image. The selected tokens include the region labels and the probabilities read from the diagram; the calculation that follows is left to the reasoning tokens.}
\label{fig:app_ex191}
\end{figure*}

\cref{fig:app_ex217,fig:app_ex261,fig:app_ex174,fig:app_ex150,fig:app_ex191,fig:app_ex132} show more responses of the base Qwen3-VL-2B-Instruct student with their visual tokens, measured as in our method: the top 20\% of tokens by the JSD between the student's predictions with the image and without it.
The examples cover a photo, a geometry figure, a document, a chart of objects, a Venn diagram, and a labeled diagram.
In each of them, the selected tokens include the facts that the student reads from the image, such as numbers, labels, and text, while the calculations that use these facts are left to the reasoning tokens.
Some words near the start of a response are also selected, such as the description of what the image shows.
Without the image, the student would begin its answer differently at these positions, so they also depend on the image.

\begin{figure*}[p]
\noindent
\begin{minipage}[c]{0.26\textwidth}\centering
\includegraphics[width=\linewidth,height=4.2cm,keepaspectratio]{figures/supp_ex/img132.jpg}\\[3pt]
{\scriptsize\raggedright How many parts of a plant are shown in this diagram?\\ \mbox{a. 2}\quad \mbox{b. 4}\quad \mbox{c. 9}\quad \mbox{d. 7}\par}
\end{minipage}\hfill
\begin{minipage}[c]{0.72\textwidth}
{\fontsize{6.3pt}{8.2pt}\selectfont\ttfamily\raggedright\input{figures/supp_ex/ex_132}\par}
\end{minipage}
\caption{Visual tokens in a correct response of the base Qwen3-VL-2B-Instruct (greedy, 182 tokens). Highlighted: the top 20\% of tokens by the student's JSD between the input with and without the image. The selected tokens include the part labels read from the diagram.}
\label{fig:app_ex132}
\end{figure*}

\end{document}